\documentclass{article}

\usepackage{microtype}
\usepackage{graphicx}
\usepackage{subcaption}
\usepackage{booktabs}
\usepackage{array}

\PassOptionsToPackage{hyphens}{url}

\usepackage{hyperref}

\usepackage[preprint]{preprint}

\makeatletter
\g@addto@macro{\UrlBreaks}{\UrlOrds}
\g@addto@macro{\UrlBreaks}{%
  \do\0\do\1\do\2\do\3\do\4\do\5\do\6\do\7\do\8\do\9%
  \do\a\do\b\do\c\do\d\do\e\do\f\do\g\do\h\do\i\do\j\do\k\do\l\do\m%
  \do\n\do\o\do\p\do\q\do\r\do\s\do\t\do\u\do\v\do\w\do\x\do\y\do\z%
  \do\A\do\B\do\C\do\D\do\E\do\F\do\G\do\H\do\I\do\J\do\K\do\L\do\M%
  \do\N\do\O\do\P\do\Q\do\R\do\S\do\T\do\U\do\V\do\W\do\X\do\Y\do\Z}
\makeatother

\usepackage{amsmath}
\usepackage{amssymb}
\usepackage{mathtools}
\usepackage{amsthm}

\preprinttitlerunning{CANest: Converting a Dense LLM into a Prefix-Nested Backbone for Multi-Budget Adaptive Inference}

\begin{document}

\twocolumn[
  \preprinttitle{CANest: Converting a Dense LLM into a Prefix-Nested Backbone for Multi-Budget Adaptive Inference}

  \preprintsetsymbol{corr}{*}

  \begin{preprintauthorlist}
    \preprintauthor{Yanqi Zhang}{tju}
    \preprintauthor{Xindian Ma}{tju}
    \preprintauthor{Peng Zhang}{tju,corr}
    \preprintauthor{Yangang Sun}{thu}
  \end{preprintauthorlist}

  \preprintaffiliation{tju}{Tianjin University, Tianjin, China}
  \preprintaffiliation{thu}{Tsinghua University, Beijing, China}
  \preprintcorrespondingauthor{Peng Zhang}{pzhang@tju.edu.cn}

  \preprintkeywords{Large Language Models, Adaptive Inference, Structured Pruning, Mixture-of-Experts, Prefix Nesting}

  \vskip 0.3in
]

\printAffiliationsAndNotice{}

\begin{abstract}
Large language models (LLMs) achieve strong performance but remain expensive to deploy across devices with different compute and memory budgets. Dense-to-Mixture-of-Experts (MoE) conversion enables adaptive inference by reorganizing a pre-trained dense model into dynamically selected experts. However, existing conversion methods produce irregular, non-nested active sets that fragment execution and key/value (K/V) caching. Efficient adaptive inference therefore depends on the structure of the active set, not just its size. We propose \textbf{Computation-Adaptive Nesting (CANest)}, a lightweight post-training framework that converts a dense LLM into a single shared prefix-nested backbone for multi-budget inference. To build this backbone, CANest reorders feed-forward network (FFN) channels and aligned attention groups using prefix-conditioned gain so that one ordering serves all widths, and repairs smaller prefixes via conflict-aware low-rank updates that preserve full-width fidelity. For each target budget, it pairs a learned, input-independent layer-wise attention schedule for compact K/V caching with token-adaptive FFN routing over contiguous prefix slices. Across LLaMA-2, LLaMA-3, and Qwen-2.5, CANest improves five-task average accuracy over LoRA-repaired dense-to-MoE baselines by up to $5.2$ points. Relative to dense LLaMA-3 8B, it achieves up to $1.48\times$/$1.74\times$ forward throughput and cuts K/V-cache memory to $60\%$/$52\%$ at the $60\%$/$50\%$ budgets, while speeding up $50\%$-budget single-request decoding by $1.41$--$1.44\times$ across $2\text{K}$--$8\text{K}$ contexts.
\end{abstract}

\section{Introduction}

\begin{figure*}[t]
    \centering
    \includegraphics[width=0.95\textwidth]{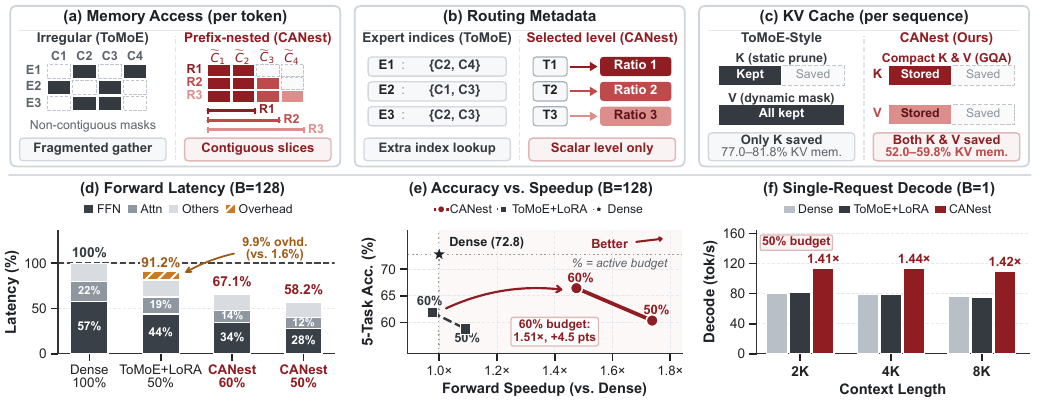}
    \caption{Prefix-nested level routing versus non-nested expert routing on LLaMA-3 8B (RTX PRO 6000). \textbf{Top (a--c):} $C_i$ and $\widetilde{C}_i$ denote channels before and after FCG reordering, $E_i$ an expert, and $R_1$--$R_3$ illustrative nested prefix levels ($K{=}7$ in experiments). Unlike ToMoE's irregular expert indices and K-only cache pruning, CANest maps each token's scalar level to a contiguous prefix and compacts both K and V caches over aligned GQA groups. \textbf{Bottom (d--f):} These structural properties drive hardware speedups at matched 50\%/60\% budgets: contiguous slicing and scalar-level routing limit routing and gather/scatter overhead to 1.6\% of dense latency (vs.\ 9.9\% for ToMoE+LoRA at 50\%) and place CANest ahead of ToMoE+LoRA on the forward accuracy--speedup frontier, while compact K/V caches and contiguous prefixes speed up single-request decoding by 1.41--1.44$\times$ over dense across 2K--8K contexts at 50\%.}
    \label{fig:system_compare}
\end{figure*}

Large language models (LLMs) remain costly to deploy across compute and
memory budgets. Structured pruning~\cite{shortgpt,slicegpt,modegpt} produces
an executable but fixed subnetwork that cannot adapt to inputs or deployment
budgets. Dense-to-Mixture-of-Experts (MoE) conversion enables conditional
computation, yet methods that route only feed-forward networks
(FFNs)~\cite{cmoe,llamamoe,dynamoe} leave attention computation and
key/value (K/V) caches dense. More fundamentally, existing conversion
methods~\cite{tomoe} produce irregular, non-nested active sets that require
per-token sorting and expert-wise regrouping, fragmenting execution and
incurring substantial overhead~(Figure~\ref{fig:system_compare}(a, d)).

Practical acceleration therefore depends on the structure of active
computation, not just its size: the remaining computation must be organized
for contiguous execution. Nested elastic models enable contiguous execution
by sharing weights across nested subnetworks and supporting multiple widths
through direct slicing~\cite{matformer,flextron}. However, they rely on
elastic pretraining from scratch~\cite{matformer} or large-scale continued
training requiring nearly $100$B tokens~\cite{flextron}. Directly
converting a dense LLM into a prefix-nested backbone is nontrivial for three reasons: (i) prefix-independent per-unit
importance scores do not ensure one
ordering effective at every width; (ii) full-width-optimized weights yield
weak smaller prefixes, and repairing them can conflict
with preserving larger ones; and (iii) token-adaptive attention makes
Q/K/V/O and K/V-cache widths input-dependent, hindering compact
autoregressive execution.

To address these challenges, we propose \textbf{Computation-Adaptive Nesting
(CANest)}, a lightweight post-training framework that converts a dense LLM
into a prefix-nested backbone without large-scale elastic training. CANest
first applies Forward Channel Greedy (FCG) to order FFN channels and aligned
attention groups by prefix-conditioned reconstruction gain so that every
prefix forms an effective subnetwork. Next, a fusable low-rank update, merged
into the backbone weights after training and thus adding no inference cost,
repairs smaller prefixes while High-Protected PCGrad (HP-PCGrad)
projects conflicting gradients to preserve larger ones. On the frozen
backbone, CANest then learns an input-independent layer-wise attention
schedule and a token-adaptive FFN gate for each target budget. At
inference, the fixed per-layer attention widths make both K- and V-cache
sizes known before decoding, enabling compact caches~(Figure~\ref{fig:system_compare}(c)),
while FFN prefixes remain token-adaptive over contiguous slices~(Figure~\ref{fig:system_compare}(b)).
One converted backbone thus serves all target budgets from shared weights,
cutting multi-budget post-training cost to roughly half of ToMoE's
(Section~\ref{subsec:setup}).

Our contributions are:
\begin{itemize}
\item We identify active-set structure, beyond size alone, as key to
practical adaptive acceleration, and formulate dense-to-nested conversion
as a post-training problem.

\item We propose \textbf{CANest}, a lightweight framework combining
prefix-conditioned ordering (FCG), fusable low-rank repair trained with
HP-PCGrad, and budget-specific policies that pair input-independent
attention schedules with token-adaptive FFN routing. At inference, CANest
enables compact K/V caches and contiguous prefix execution on one shared
backbone.

\item Across LLaMA-2, LLaMA-3, and Qwen-2.5, CANest improves five-task
average accuracy over LoRA-repaired dense-to-MoE baselines by up to $5.2$ points at
comparable active-parameter ratios. On LLaMA-3 8B, CANest limits routing and
gather/scatter overhead to $1.6\%$ of dense latency (vs.\ $9.9\%$ for
ToMoE+LoRA at $50\%$)~(Figure~\ref{fig:system_compare}(d)); at the $60\%$/$50\%$ budgets,
CANest achieves up to $1.48\times$/$1.74\times$ forward throughput and cuts
K/V-cache memory to $60\%$/$52\%$ relative to the dense model~(Figure~\ref{fig:system_compare}(c, e)).
At the $50\%$ budget, CANest also speeds up single-request decoding by
$1.41$--$1.44\times$ over dense across $2\text{K}$--$8\text{K}$
contexts~(Figure~\ref{fig:system_compare}(f)).
\end{itemize}

\section{Related Work}

\paragraph{Dynamic routing and active-set structure.}
Sparse MoEs activate subsets of experts via learned
routing~\cite{gshard,switch,deepseekmoe}, while contextual sparsity activates
neurons conditionally on the input~\cite{dejavu,teal,wina}. However, expert-
or index-specific routing yields non-nested active sets. CANest
instead organizes capacity as nested shared-prefix levels for
contiguous execution.

\paragraph{Post-training conversion of dense LLMs.}
Structured pruning yields a fixed subnetwork~\cite{llmpruner,flap,shortgpt,slicegpt,modegpt,sleb},
whereas dense-to-MoE conversion repurposes a dense model for routed execution
via continual training or upcycling~\cite{llamamoe,upit,dense2moe},
shared/routed FFN partitioning (CMoE~\cite{cmoe}), or dynamic structured
pruning over frozen weights (ToMoE~\cite{tomoe}). In contrast, CANest
reorganizes both FFN channels and attention units into one shared
prefix-nested backbone across budgets.

\begin{figure*}[t]
    \centering
    \includegraphics[width=0.95\textwidth]{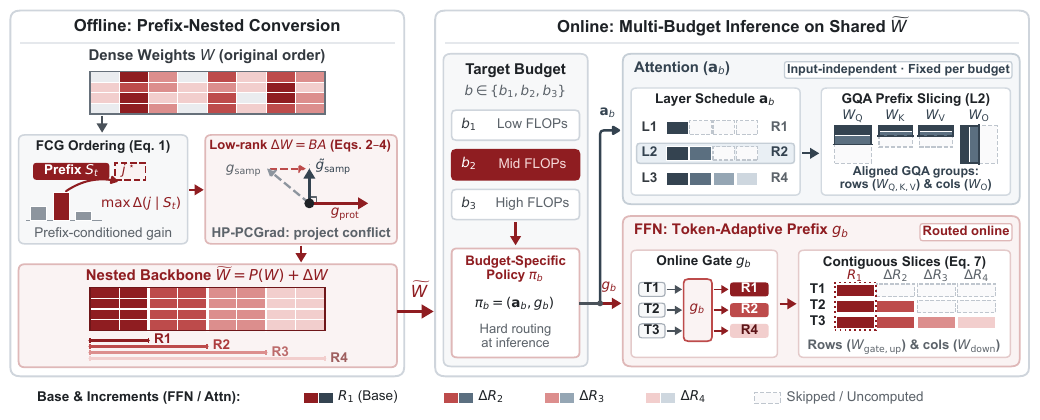}
    \caption{Overview of CANest. \textbf{Offline conversion (left):} On dense weights $W$, FCG reorders attention GQA units and FFN channels into nested prefixes, and HP-PCGrad trains a fusable low-rank update $\Delta W$ that repairs narrow prefixes while protecting high-capacity anchors, yielding one shared backbone $\widetilde{W}$. \textbf{Online inference (right):} For each target budget $b$, a separate policy $\pi_b$---a layer-wise attention schedule $\mathbf{a}_b$ and a token-adaptive FFN gate $g_b$---is trained offline on frozen $\widetilde{W}$ via Gumbel-Softmax and applies hard routing at inference. Attention follows the input-independent schedule $\mathbf{a}_b$ across layers to slice aligned GQA groups, while $g_b$ routes each token ($T_1$--$T_3$) online to an illustrative prefix ($R_1, R_2, R_4$; $K{=}7$ in experiments) executed as base $R_1$ plus incremental slices $\Delta R_2$--$\Delta R_4$.}
    \label{fig:method_overview}
\end{figure*}

\paragraph{Nested and elastic models.}
MatFormer~\cite{matformer} pretrains nested widths from scratch.
Flextron~\cite{flextron}, DynaMoE~\cite{dynamoe}, and
LLaMaFlex~\cite{llamaflex} obtain elastic models via substantial continued
training. AmoebaLLM~\cite{amoeballm} mitigates cross-subnetwork interference
with shape-aware mixtures of LoRAs. CANest builds nested prefixes via
prefix-conditioned reconstruction gains (replacing prefix-independent
ranking) and repairs all widths with a single set of fusable low-rank
updates. Its budget-specific GQA~\cite{gqa} attention schedules and
token-adaptive FFN prefixes jointly enable compact K/V caching and shared
incremental execution.

\section{Method}

CANest targets standard dense Transformer LLMs with multi-head attention
(MHA) or GQA. Given pre-trained weights $W$ and $K$ nested prefix levels
$R_1\subset\cdots\subset R_K$ with retention ratios $0<r_1<\cdots<r_K=1$,
offline conversion (Figure~\ref{fig:method_overview}) builds one shared
backbone $\widetilde{W}=P(W)+\Delta W$ from an FCG permutation $P(\cdot)$
(Section~\ref{subsec:fcg}) and a fusable low-rank update $\Delta W$ trained
with HP-PCGrad (Section~\ref{subsec:conversion}). On the frozen
$\widetilde{W}$, each target FLOP budget $b$ indexes an offline-learned
policy $\pi_b=(\mathbf{a}_b,g_b)$ pairing an input-independent attention
schedule with a token-adaptive FFN gate (Section~\ref{subsec:gates}); at
inference, FFN prefixes execute as a shared base plus incremental slices
(Section~\ref{subsec:runtime}). Because prefix slicing scales projection
FLOPs and active weights together, $b$ closely tracks the active-parameter
ratio.

\subsection{Forward Channel Greedy}
\label{subsec:fcg}

Each prunable module needs one ordering shared across budgets, with different
widths realized by its prefixes, yet prefix-independent rankings ignore redundancy with
the current prefix. To evaluate each candidate in the context of the current prefix, we introduce Forward Channel Greedy (FCG). As shown in Figure~\ref{fig:method_overview} (left), FCG greedily builds the ordering from marginal reconstruction gains.

We consider $K$ prefix levels with retention ratios
$0<r_1<\cdots<r_K=1$, where $r_k$ is the fraction of units retained at
level $k$; in our experiments, we set
$(r_1,\ldots,r_K)=(0.25,0.375,0.5,0.625,0.75,0.875,1.0)$ ($K=7$).
For module $m$, $\Omega_m$ denotes all units to be ranked. An FFN unit is one
intermediate channel spanning the corresponding gate/up rows and
down-projection column. Under MHA, an attention unit is one head; under
GQA, it consists of one KV head and its associated query heads.
This grouping aligns the Q/K/V/O projections and makes K/V-cache widths follow the prefix boundaries.

Given cached inputs $H_m$ and dense outputs $Y_m$, we define the
reconstruction error using an active set $S$ as
$\mathcal E_m(S)=\|Y_m-\hat Y_m(H_m;S)\|_F^2$, where $\hat Y_m$ uses only
units in $S$ with frozen weights. Starting from $S_0=\emptyset$, FCG updates
the active set by selecting the top $q_t$ remaining units according to their
marginal error reduction:
\begin{equation}
\label{eq:fcg_selection}
\begin{aligned}
\Delta_m(j\mid S_t)
&=\mathcal E_m(S_t)-\mathcal E_m(S_t\cup\{j\}),\\
\mathcal U_t
&=\operatorname{TopK}_{q_t}
\left(\{\Delta_m(j\mid S_t)\}_{j\in\Omega_m\setminus S_t}\right),\\
S_{t+1}
&=S_t\cup\mathcal U_t,
\end{aligned}
\end{equation}
where $\Delta_m(j\mid S_t)$ measures the reduction in reconstruction error
from adding unit $j$ to $S_t$, and $\mathcal U_t$ contains the top $q_t$
remaining units selected at iteration $t$. We set $q_t=1$ for attention and
$q_t=\min(q_{\max},|\Omega_m\setminus S_t|)$ for FFN, with
$q_{\max}=128$. Thus, attention performs exact unitwise
greedy selection, whereas FFN selects up to $128$ units per score evaluation
and rescores after each batch update.

FCG appends units in selection order to form
$P_m=(p_1,\ldots,p_{|\Omega_m|})$, with units in each FFN batch sorted by
their pre-update scores. The first $n_{m,k}=\lceil r_k|\Omega_m|\rceil$ units define
the level-$k$ prefix $R_k$, yielding nested prefixes $R_1\subset\cdots\subset R_K$.

\subsection{Fusable Low-Rank Conversion}
\label{subsec:conversion}

Using the original dense weights for narrow-prefix execution leads to severe
performance degradation. We therefore introduce fusable low-rank conversion
to adapt all prefixes within a single shared backbone without adding
inference branches. As shown in Figure~\ref{fig:method_overview}, we freeze
the FCG-reordered weights $P(W)$ and add an independent low-rank update~\cite{lora} to
each FFN and attention projection. Let $\theta$ denote all trainable
low-rank factors. For a projection matrix $W$, the update is
$\Delta W=BA$, yielding $\widetilde W=P(W)+\Delta W$.

For input $x$, let $f_{\mathrm{dense}}(x;W)$ denote the output distribution
of the frozen dense teacher, and let $f_r(x;\widetilde W(\theta))$ denote
that of the converted model using ratio-$r$ prefixes throughout. Because
narrower prefixes incur larger truncation errors, we sample a non-full level
$s\in\{1,\ldots,K-1\}$ with ratio $r_s$ according to
$p(s)\propto r_s^{-1/2}$. Accordingly, we use a sampled-prefix KL loss to adapt the sampled level and an anchor loss to preserve the performance of the full and high-ratio levels:
\begin{equation}
\label{eq:conversion_losses}
\begin{aligned}
\mathcal{L}_{\mathrm{samp}}^{\mathrm{KL}}
&=
D_{\mathrm{KL}}\!\left(
f_{\mathrm{dense}}(x;W)\,\|\,f_{r_s}(x;\widetilde W(\theta))
\right),\\
\mathcal{L}_{\mathrm{anchor}}
&=
\lambda_{\mathrm{full}}
D_{\mathrm{KL}}\!\left(
f_{\mathrm{dense}}(x;W)\,\|\,f_{r_K}(x;\widetilde W(\theta))
\right)\\
&\quad+
\lambda_{\mathrm{high}}
D_{\mathrm{KL}}\!\left(
f_{\mathrm{dense}}(x;W)\,\|\,f_{r_h}(x;\widetilde W(\theta))
\right).
\end{aligned}
\end{equation}
We set $r_K{=}1$ ($\lambda_{\mathrm{full}}{=}2$) and $r_h{=}0.875$
($\lambda_{\mathrm{high}}{=}1$).

Because output-level KL losses do not directly constrain intermediate errors,
we add normalized local reconstruction using cached activations. At step $t$,
we select one layer in round-robin order and let $\mathcal M_t$ contain its
FFN and attention output projections. For these modules, the normalized
reconstruction error and local loss are
\begin{equation}
\label{eq:local_reconstruction}
\begin{aligned}
\ell_m^{\mathrm{local}}(r_s)
&=
\frac{
\operatorname{MSE}\!\left(
Y_m^{r_s},
\operatorname{sg}(Y_m^{\mathrm{dense}})
\right)}
{
\operatorname{mean}\!\left[
\operatorname{sg}(Y_m^{\mathrm{dense}})^2
\right]+\epsilon
},\\
\mathcal{L}_{\mathrm{local}}
&=
\frac{\lambda_{\mathrm{local}}}{|\mathcal M_t|}
\sum_{m\in\mathcal M_t}\ell_m^{\mathrm{local}}(r_s),
\end{aligned}
\end{equation}
where $Y_m^{r_s}$ and $Y_m^{\mathrm{dense}}$ are module $m$'s prefix and
dense outputs; $\operatorname{sg}$ denotes stop-gradient; and
$\epsilon=10^{-6}$. The denominator normalizes the error by the dense-output
energy, $|\mathcal M_t|$ counts the selected modules, and $\lambda_{\mathrm{local}}$ weights the local loss, with
$\lambda_{\mathrm{local}}=1$ in all experiments.

Because repairing sampled prefixes and preserving high-capacity anchors
update the same low-rank factors $\theta$, their gradients conflict in
$\sim70\%$ of calibration mini-batches, especially for attention
(Table~\ref{tab:gradient_conflict}). HP-PCGrad (an asymmetric variant of
PCGrad~\cite{pcgrad})
preserves the combined anchor gradient
$g_{\mathrm{prot}}=\nabla_\theta\mathcal L_{\mathrm{anchor}}$ and projects
only the sampled-prefix gradient
$g_{\mathrm{samp}}=\nabla_\theta
\mathcal L_{\mathrm{samp}}^{\mathrm{KL}}$ in the global factor space:
\begin{equation}
\label{eq:high_protected_pcgrad}
\begin{aligned}
\widetilde g_{\mathrm{samp}}
&=
\begin{cases}
g_{\mathrm{samp}}
-\dfrac{g_{\mathrm{samp}}^\top g_{\mathrm{prot}}}
{\|g_{\mathrm{prot}}\|_2^2}g_{\mathrm{prot}},
& g_{\mathrm{samp}}^\top g_{\mathrm{prot}}<0,\\[5pt]
g_{\mathrm{samp}},
& \text{otherwise},
\end{cases}\\
g_{\mathrm{update}}
&=
g_{\mathrm{prot}}
+\widetilde g_{\mathrm{samp}}
+\nabla_\theta\mathcal L_{\mathrm{local}}.
\end{aligned}
\end{equation}
This projection removes the component of $g_{\mathrm{samp}}$ that opposes
$g_{\mathrm{prot}}$, while the local gradient bypasses the projection. After training, $\Delta W$ is merged into $P(W)$.

\begin{table}[t]
\caption{Low/full gradient conflict on LLaMA-3 8B. \emph{Cos.\ All} and
\emph{Cos.\ Attn} are cosine similarities over all and attention conversion
parameters. \emph{Conflict} is the fraction with
$g_{r_{\mathrm{low}}}^{\top}g_{r_K}<0$, where $g_r$ is the KL gradient under
uniform execution at ratio $r$.}
\label{tab:gradient_conflict}
\centering
\footnotesize
\begin{tabular}{cc|ccc}
\toprule
Low & High & Cos.\ All & Cos.\ Attn & Conflict \\
\midrule
0.250 & 1.000 & $-0.047$ & $-0.157$ & 0.71 \\
0.375 & 1.000 & $-0.046$ & $-0.168$ & 0.67 \\
0.500 & 1.000 & $-0.050$ & $-0.168$ & 0.67 \\
\bottomrule
\end{tabular}
\vskip -0.1in
\end{table}

\begin{figure*}[t]
    \centering
    \includegraphics[width=0.95\textwidth]{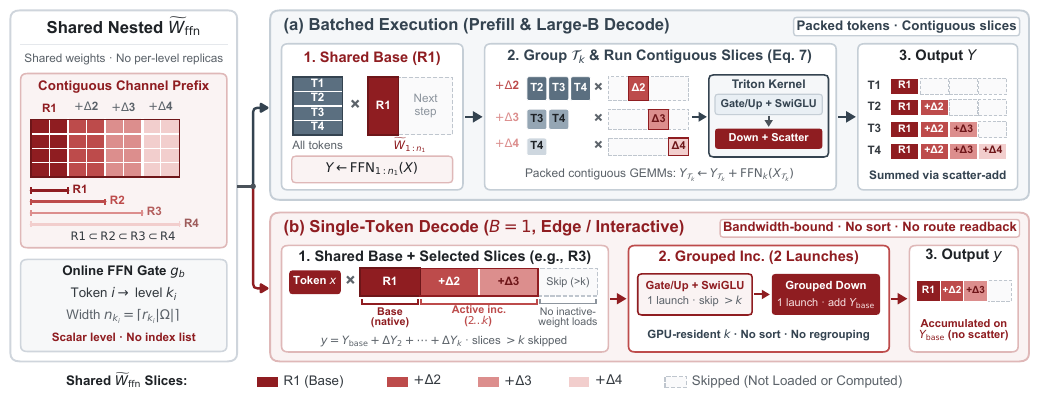}
    \caption{Prefix-nested FFN execution on a single shared weight $\widetilde{W}_{\mathrm{ffn}}$. For each token $i$, gate $g_b$ outputs a scalar prefix level $k_i$ specifying its active channel width $n_{k_i}$. \textbf{(a) Batched execution:} all tokens first compute the shared base prefix $R_1$; tokens requiring wider prefixes are grouped by incremental slice (illustrative $\mathcal{T}_k$ for $+\Delta 2$--$+\Delta 4$; $K{=}7$ in experiments), processed by fused Triton kernels, and combined via scatter-add. \textbf{(b) Single-token decode ($B{=}1$):} the token runs native base $R_1$ ($Y_{\mathrm{base}}$) followed by two grouped incremental launches using GPU-resident level $k$, skipping inactive slices ($>{k}$) without loading their weights and accumulating directly into $Y_{\mathrm{base}}$ without sorting, regrouping, or route readback.}
    \label{fig:triton_runtime}
\end{figure*}

\subsection{Budget-Specific Attention Scheduling and FFN Routing}
\label{subsec:gates}

After conversion, the shared backbone exposes $K$ prefix levels, but uniform allocation cannot adapt attention widths across layers or FFN widths across
tokens. We therefore freeze $\widetilde W$ and learn a budget-specific policy
to allocate prefix levels.
As shown in the online-inference panel of
Figure~\ref{fig:method_overview}, for each normalized FLOP budget $b$, the policy
$\pi_b=(\mathbf a_b,g_b)$ uses
$\mathbf a_b=(a_{b,1},\ldots,a_{b,L})$ to assign an attention level to each
of the $L$ layers and $g_b$ to select an FFN level for each token and layer. Each budget $b$ indexes a separate policy rather than serving as a gate input.

Attention and FFN use different adaptation granularities. We adopt an
input-independent attention schedule because attention levels determine both
the persistent K/V-cache width and the Q/K/V/O prefix boundaries. Changing
the level after prefill would require recomputing missing K/V history and
disrupt regular batching. We therefore fix $\mathbf a_b$ per budget before
decoding, whereas FFN routing remains token-adaptive because it affects only current-token computation.
Section~\ref{subsec:ablations} further shows that
prompt-conditioned attention scheduling provides no additional gain.

The attention scheduler maps layer $\ell$'s learned embedding
to a distribution $\rho^{\mathrm{attn}}_{b,\ell}$ over the $K$ prefix
levels. The FFN gate produces $\rho^{\mathrm{ffn}}_{b,\ell,i}$ from token
$i$'s current representation and a learned layer embedding. During training,
both apply hard-forward Gumbel-Softmax~\cite{gumbel} with straight-through
gradients~\cite{ste}, while their soft probabilities support differentiable
FLOP estimation. At inference, Gumbel noise is disabled and both apply
deterministic hard selection, $a_{b,\ell}=\arg\max_k\rho^{\mathrm{attn}}_{b,\ell,k}$
and $\arg\max_k\rho^{\mathrm{ffn}}_{b,\ell,i,k}$.

To match budget $b$ during training, we use the soft routing probabilities to
compute the expected prefix ratios. Specifically,
$\bar r_b^{\mathrm{attn}}$ averages
$\sum_k\rho^{\mathrm{attn}}_{b,\ell,k}r_k$ over layers, while
$\bar r_b^{\mathrm{ffn}}$ averages
$\sum_k\rho^{\mathrm{ffn}}_{b,\ell,i,k}r_k$ over training mini-batches,
layers, and tokens. Using a reference length of $T_{\mathrm{ref}}=4096$, we
compute the normalized differentiable FLOP estimate as follows:
\begin{equation}
\label{eq:soft_flop_ratio}
\widehat{\mathcal C}_b^{\mathrm{soft}}
=
\frac{
C_{\mathrm{ffn}}\bar r^{\mathrm{ffn}}_b+
C_{\mathrm{attn}}(T_{\mathrm{ref}})
\bar r^{\mathrm{attn}}_b
}{
C_{\mathrm{ffn}}+
C_{\mathrm{attn}}(T_{\mathrm{ref}})
},
\end{equation}
where $C_{\mathrm{ffn}}$ is the dense FFN cost, and
$C_{\mathrm{attn}}(T_{\mathrm{ref}})
=C_{\mathrm{qkvo}}+C_{\mathrm{qk/av}}(T_{\mathrm{ref}})$ is the dense
attention cost at $T_{\mathrm{ref}}$.

To preserve model quality while meeting budget $b$ and avoiding routing
collapse, we train the attention scheduler and FFN gate with the following
objective:
\begin{equation}
\label{eq:policy_loss}
\mathcal L_{\mathrm{pol}}
=
D_{\mathrm{KL}}(p_T\|p_b)
+\lambda_{\mathrm{bud}}
(\widehat{\mathcal C}_b^{\mathrm{soft}}-b)^2
+\lambda_{\mathrm{bal}}\mathcal L_{\mathrm{bal}},
\end{equation}
where $p_T$ and $p_b$ are the output distributions of the dense teacher and
budgeted model. The KL term distills the teacher, the budget term matches the
target FLOP ratio, and $\mathcal L_{\mathrm{bal}}$ prevents routing collapse.
We set $\lambda_{\mathrm{bud}}=20$ and $\lambda_{\mathrm{bal}}=0.08$ to
weight the budget-matching and routing-balance losses, respectively.

\subsection{Efficient Prefix Execution}
\label{subsec:runtime}

Because all prefix levels share one contiguous FFN weight without per-level
replicas, our Triton~\cite{triton} runtime splits execution into two paths to
match opposite hardware bottlenecks~(Figure~\ref{fig:triton_runtime}): batched
passes suffer from fragmented GEMMs across mixed token widths, whereas
single-token decoding is memory-bandwidth- and launch-bound. For module $m$,
recall $n_{m,k}=\lceil r_k|\Omega_m|\rceil$, let $k_i$ be token $i$'s scalar
level, and $\mathrm{FFN}_{u:v}$ denote channels $u$--$v$.

\paragraph{Batched execution.}
To retain dense contiguous GEMMs in batched prefill and large-batch
decode~(Figure~\ref{fig:triton_runtime}(a)), we compute the shared base
prefix for all tokens and accumulate incremental slices over active token
sets:
\begin{equation}
\label{eq:runtime_execution}
\begin{aligned}
Y
&\leftarrow \mathrm{FFN}_{1:n_{m,1}}(X),\\
\mathcal T_k
&=\{i\mid k_i\ge k\},\qquad k=2,\ldots,K,\\
Y_{\mathcal T_k}
&\leftarrow
Y_{\mathcal T_k}
+
\mathrm{FFN}_{n_{m,k-1}+1:n_{m,k}}(X_{\mathcal T_k}),
\end{aligned}
\end{equation}
where $\leftarrow$ denotes assignment. On device, Triton packs rows in each
$\mathcal T_k$, fuses gate/up with SwiGLU~\cite{swiglu} on contiguous slices,
and scatter-adds down outputs into $Y$.

\paragraph{Single-token decoding ($B=1$).}
When decoding one token at a time~(Figure~\ref{fig:triton_runtime}(b)),
sorting, scatter, and CPU route readback become unnecessary overhead.
Following the same base-plus-increment sum
$y = Y_{\mathrm{base}} + \Delta Y_2 + \cdots + \Delta Y_k$, native linear
layers compute base $R_1$ ($Y_{\mathrm{base}}$); one grouped Triton launch
runs gate/up and SwiGLU for active slices $2,\ldots,k$ using GPU-resident
$k$, skipping slices $>k$ without loading inactive weights; and one grouped
down launch accumulates directly into $Y_{\mathrm{base}}$. Small-batch
decoding reuses this path to avoid sorting and route readback.

\paragraph{Attention and K/V cache.}
Since $\mathbf a_b$ is fixed per budget before decoding, each layer slices
aligned head or GQA prefixes from shared attention weights and allocates
compact K and V caches matching only the scheduled width.

\section{Experiments}

\subsection{Setup}
\label{subsec:setup}

\paragraph{Models and evaluation.}
We evaluate LLaMA-2 7B~\cite{llama2}, LLaMA-3 8B~\cite{llama3}, and
Qwen-2.5 14B~\cite{qwen25} on five zero-shot tasks: ARC-Easy,
ARC-Challenge~\cite{arc}, PIQA~\cite{piqa}, WinoGrande~\cite{winogrande},
and HellaSwag~\cite{hellaswag}, using LM-Evaluation-Harness~\cite{lmeval}
(acc-norm except on WinoGrande). Unless noted, WikiText-2~\cite{wikitext}
perplexity (PPL) uses complete $4096$-token windows. We also evaluate 5-shot
MMLU~\cite{mmlu} on LLaMA-3 8B (full breakdown in
Appendix~\ref{app:mmlu_results}).

\paragraph{Implementation.}
FCG uses $32$ calibration sequences capped at $16{,}382$ tokens. We use $10{,}000$ length-$2048$ sequences ($20.5$M
tokens) for conversion and $10{,}000$ length-$1024$ sequences ($10.2$M
tokens) for per-budget policy learning, both sampled from a shared
RedPajama~\cite{redpajama}--Alpaca~\cite{alpaca} mixture with the FP16
backbone frozen. We train on a single NVIDIA RTX PRO 6000 GPU. On
LLaMA-3 8B, one-time conversion takes $\sim 3.5$ GPU-hours ($0.07$ for FCG,
$3.4$ for low-rank repair) and each $4.06$M-parameter policy takes $\sim 2$
GPU-hours, totaling $\sim 9.5$ GPU-hours for three budgets (vs.\ $\sim 18$
for ToMoE at $\sim 6$ each).

\paragraph{Baselines.}
Our primary conversion baselines are CMoE~\cite{cmoe} and ToMoE~\cite{tomoe}.
To control for adaptation capacity, we add weight-merged low-rank KL repair
(no extra inference branches) matching CANest's trainable LoRA parameter count
(CMoE+LoRA, ToMoE+LoRA). Both use official code under a shared data protocol;
Appendix~\ref{app:full_main} details cross-protocol comparisons against
published ToMoE results. Accuracy (Table~\ref{tab:main}) and runtime
(Table~\ref{tab:efficiency}, Figure~\ref{fig:system_compare}) evaluate the
same merged ToMoE+LoRA checkpoints.
Because CMoE compresses only FFNs, matching total active parameters requires
a lower FFN fraction. Table~\ref{tab:main} also includes
MoDeGPT-Alpaca~\cite{modegpt} and DISP-LLM~\cite{displlm} at comparable
budgets. Additional baselines
(ShortGPT~\cite{shortgpt}, SliceGPT~\cite{slicegpt}, LLM
Surgeon~\cite{llmsurgeon}, and LLaMA-MoE~\cite{llamamoe}) appear in
Appendix~\ref{app:full_main}, and a Flextron~\cite{flextron} comparison under its suite appears in
Appendix~\ref{app:adaptation_cost}.

\begin{table*}[t]
\caption{Five-task zero-shot accuracy at comparable active-parameter ratios.
Active Params are measured under hard selections for CANest, CMoE+LoRA, and
ToMoE+LoRA. CMoE+LoRA and ToMoE+LoRA use official code under our shared data
and protocol with matched-parameter low-rank KL repair; best/second-best
non-dense results are bold/\underline{underlined}.}
\label{tab:main}
\centering
\footnotesize
\setlength{\tabcolsep}{4pt}
\renewcommand{\arraystretch}{1.0}
\begin{tabular}{lll|ccccc|c}
\toprule
Model & Active Params & Method & ARC-e & ARC-c & PIQA & WinoG. & HellaS. & Average \\
 & & & acc-norm & acc-norm & acc-norm & acc & acc-norm & \\
\midrule
LLaMA-3 8B & 100.0\% & Dense & 77.78 & 53.24 & 80.74 & 72.85 & 79.18 & 72.76 \\
\cmidrule{2-9}
 & 74.8\% & CMoE+LoRA & \underline{69.07} & 41.21 & \underline{75.30} & 66.06 & \underline{68.32} & 63.99 \\
 & 70.3\% & ToMoE+LoRA & 68.64 & \underline{43.26} & 74.10 & \textbf{68.27} & 68.26 & \underline{64.51} \\
 & 68.3\% & \textbf{CANest (Ours)} & \textbf{77.44} & \textbf{49.74} & \textbf{79.27} & \underline{68.19} & \textbf{72.23} & \textbf{69.37} \\
\cmidrule{2-9}
 & 64.7\% & CMoE+LoRA & 63.01 & 34.73 & 71.00 & 62.43 & 61.54 & 58.54 \\
 & 60.6\% & ToMoE+LoRA & \underline{65.19} & \underline{39.76} & \underline{73.67} & \underline{65.59} & \underline{65.48} & \underline{61.94} \\
 & 59.2\% & \textbf{CANest (Ours)} & \textbf{73.70} & \textbf{45.65} & \textbf{78.24} & \textbf{66.14} & \textbf{68.53} & \textbf{66.45} \\
\cmidrule{2-9}
 & 54.6\% & CMoE+LoRA & 54.76 & 31.57 & 67.68 & 57.70 & 53.50 & 53.04 \\
 & 50.7\% & ToMoE+LoRA & \underline{61.45} & \underline{36.77} & \underline{71.11} & \textbf{63.85} & \textbf{60.92} & \underline{58.82} \\
 & 49.7\% & \textbf{CANest (Ours)} & \textbf{66.20} & \textbf{38.48} & \textbf{75.57} & \underline{61.48} & \underline{60.20} & \textbf{60.39} \\
\midrule
LLaMA-2 7B & 100.0\% & Dense & 74.58 & 46.25 & 79.11 & 69.06 & 75.99 & 69.00 \\
\cmidrule{2-9}
 & 62.4\% & CMoE+LoRA & 54.92 & 30.46 & 67.74 & 59.59 & 56.78 & 53.90 \\
 & 60.0\% & MoDeGPT-Alpaca & 59.76 & 34.73 & 70.35 & 64.40 & 58.63 & 57.57 \\
 & 60.3\% & ToMoE+LoRA & \underline{59.93} & \underline{35.15} & \underline{71.71} & \underline{64.80} & \underline{63.68} & \underline{59.06} \\
 & 60.0\% & \textbf{CANest (Ours)} & \textbf{70.88} & \textbf{40.27} & \textbf{77.04} & \textbf{64.88} & \textbf{68.32} & \textbf{64.28} \\
\cmidrule{2-9}
 & 54.1\% & CMoE+LoRA & 46.04 & 27.73 & 64.04 & 55.41 & 46.93 & 48.03 \\
 & 50.7\% & ToMoE+LoRA & \underline{57.66} & \underline{32.34} & \underline{70.18} & \textbf{61.80} & \underline{59.70} & \underline{56.34} \\
 & 50.4\% & \textbf{CANest (Ours)} & \textbf{58.84} & \textbf{33.28} & \textbf{73.50} & \underline{59.59} & \textbf{62.40} & \textbf{57.52} \\
\midrule
Qwen-2.5 14B & 100.0\% & Dense & 79.12 & 58.87 & 81.99 & 75.30 & 82.91 & 75.64 \\
\cmidrule{2-9}
 & 51.8\% & CMoE+LoRA & 53.79 & 32.08 & 65.78 & 58.09 & 53.86 & 52.72 \\
 & 50.0\% & DISP-LLM & \underline{65.87} & \underline{37.99} & \underline{72.20} & \textbf{58.51} & 60.63 & \underline{59.04} \\
 & 50.4\% & ToMoE+LoRA & 61.99 & 36.09 & 71.55 & \underline{58.41} & \underline{60.79} & 57.77 \\
 & 50.2\% & \textbf{CANest (Ours)} & \textbf{67.47} & \textbf{44.62} & \textbf{76.12} & 57.93 & \textbf{68.50} & \textbf{62.93} \\
\bottomrule
\end{tabular}
\vskip -0.1in
\end{table*}

\subsection{Main Results}
\label{subsec:main_results}

\paragraph{Five-task accuracy.}
Table~\ref{tab:main} reports five-task zero-shot accuracy at comparable
active-parameter ratios. Low-rank repair consistently improves ToMoE by
$2.1$--$5.0$ points across all nine settings (Appendix~\ref{app:full_main}).
CANest further outperforms ToMoE+LoRA by $1.6$--$4.9$ points on LLaMA-3 8B,
$1.2$--$5.2$ points on LLaMA-2 7B, and $5.2$ points on Qwen-2.5 14B, while
exceeding CMoE+LoRA by $5.4$--$10.4$ points across all groups. It achieves
the highest average in every group at comparable or fewer active parameters.
Results for Qwen3-8B~\cite{qwen3} appear in
Appendix~\ref{app:full_main}.

\paragraph{Full-width fidelity and 5-shot MMLU.}
On LLaMA-3 8B at full width ($r_K{=}1$), the converted CANest backbone
retains dense-level accuracy on both the five-task average ($73.3\%$ vs.\
$72.8\%$ dense) and 5-shot MMLU ($64.4\%$ vs.\ $65.3\%$ dense). At compressed budgets, CANest outperforms ToMoE+LoRA on MMLU by
$6.5$/$10.8$ points near $60\%$/$70\%$ ($39.27\%$ vs.\ $32.81\%$; $48.95\%$
vs.\ $38.11\%$) and still beats CMoE+LoRA ($38.56\%$/$45.51\%$) with
$5.3$--$6.3$ percentage points fewer active parameters (full table appears in
Appendix~\ref{app:mmlu_results}).

\paragraph{Data and seed robustness.}
On LLaMA-3 8B, CANest shows low five-task accuracy variance across four
FCG calibration settings ($54.3 \pm 0.7\%$ across uniformly pruned
prefixes after repair; $73.2 \pm 0.1\%$ at full width) and three policy seeds
($66.7 \pm 0.2\%$ at $60\%$).

\begin{table*}[t]
\caption{Inference throughput (tokens/s) and K/V-cache ratio on FP16 LLaMA-3 8B
on a single NVIDIA RTX PRO 6000 GPU. Forward uses length-$1024$ inputs; cached
decoding generates $64$ tokens across single-request ($B{=}1$, $2\text{K}$--$8\text{K}$
prompts), batched $4\text{K}$-context ($B{=}16$--$64$), and high-concurrency
short-context ($S{=}32$, $B{=}1536, 4608$) regimes. Within each regime, all
methods use matched runtime settings (Appendix~\ref{app:runtime_details});
K/V cache is normalized to Dense ($100\%$).}
\label{tab:efficiency}
\centering
\footnotesize
\setlength{\tabcolsep}{3.6pt}
\renewcommand{\arraystretch}{1.0}
\begin{tabular}{@{}c l | r r | r r r | r r r | r r | r@{}}
\toprule
 & & \multicolumn{2}{c|}{Forward ($S{=}1024$)} & \multicolumn{3}{c|}{Decode $B{=}1$} & \multicolumn{3}{c|}{Decode $S{=}4096$} & \multicolumn{2}{c|}{High-Conc.\ ($S{=}32$)} & K/V \\
\cmidrule(lr){3-4}\cmidrule(lr){5-7}\cmidrule(lr){8-10}\cmidrule(lr){11-12}
Budget & Method & B128 & B256 & 2K & 4K & 8K & B16 & B32 & B64 & B1536 & B4608 & (\%) \\
\midrule
100\% & Dense  & 18{,}296 & 18{,}383 &  80.2 &  78.5 &  76.6 &   702.1 & 1{,}065.2 & 1{,}534.0 & 15{,}890 & 16{,}860 & 100.0 \\
\midrule
60\%  & ToMoE+LoRA & 17{,}848 & 17{,}910 &  76.3 &  74.2 &  70.9 &   273.7 &   422.0 &   562.0 &  8{,}323 &  9{,}569 &  81.8 \\
      & \textbf{CANest} & \textbf{26{,}989} & \textbf{27{,}259} & \textbf{102.6} & \textbf{101.3} & \textbf{97.2} & \textbf{949.1} & \textbf{1{,}517.2} & \textbf{2{,}179.3} & \textbf{22{,}516} & \textbf{24{,}882} & \textbf{59.8} \\
\midrule
50\%  & ToMoE+LoRA & 19{,}974 & 20{,}127 &  81.7 &  78.8 &  75.6 &   296.5 &   447.4 &   592.8 &  9{,}260 & 10{,}760 &  77.0 \\
      & \textbf{CANest} & \textbf{31{,}788} & \textbf{31{,}430} & \textbf{113.3} & \textbf{113.0} & \textbf{109.0} & \textbf{1{,}053.5} & \textbf{1{,}685.3} & \textbf{2{,}489.7} & \textbf{25{,}073} & \textbf{28{,}314} & \textbf{52.0} \\
\bottomrule
\end{tabular}
\vskip -0.1in
\end{table*}

\subsection{Inference Efficiency}
\label{subsec:efficiency}

\paragraph{Forward throughput.}
Table~\ref{tab:efficiency} reports FP16 LLaMA-3 8B throughput and K/V-cache
memory across four serving regimes under matched runtime settings
(including ToMoE-specific kernels; Appendix~\ref{app:runtime_details}).
On length-$1024$ forward passes ($B{=}128, 256$), CANest reaches $1.48\times$
and $1.71$--$1.74\times$ dense throughput at the $60\%$ and $50\%$ budgets,
respectively (vs.\ $0.97$--$0.98\times$ and $1.09\times$ for
ToMoE+LoRA), turning most compute savings into realized speedup.

\paragraph{Cached decoding and K/V-cache memory.}
By fixing attention widths per budget in aligned GQA units, CANest
cuts K/V-cache memory to $59.8\%$ and $52.0\%$ of dense at the $60\%$ and
$50\%$ budgets (vs.\ $81.8\%$ and $77.0\%$ for ToMoE+LoRA). In single-request
decoding ($B{=}1$, $2\text{K}$--$8\text{K}$ prompts), CANest reaches
$1.41$--$1.44\times$ dense speed at the $50\%$ budget ($1.27$--$1.29\times$
at $60\%$), whereas ToMoE+LoRA remains near or below dense ($0.93$--$1.02\times$). In
batched $4\text{K}$ ($B{=}16$--$64$) and high-concurrency
($B{=}1536, 4608$) decoding, CANest reaches $1.35$--$1.62\times$ and
$1.42$--$1.68\times$ dense throughput, whereas ToMoE+LoRA drops to
$0.37$--$0.64\times$ because experts run separately without sharing
overlapping channels, weight accesses stay indexed (especially down
projections), and token sorting and routing add overhead.

\paragraph{Cross-GPU generalization.}
Across RTX PRO 6000, RTX 5090, and H100 80GB, CANest reaches at least
$1.25\times$ dense throughput on all $24$ shared forward and decode
configurations ($1.25$--$1.78\times$; Appendix~\ref{app:runtime_details}),
including $1.25$--$1.55\times$ on H100 where ToMoE+LoRA drops to
$0.33$--$0.69\times$.

\paragraph{Runtime ablations and static upper bound.}
Unlike non-nested expert routing (e.g., ToMoE and CMoE), CANest's
nested prefixes enable both shared incremental execution and contiguous
weight layout. At the $60\%$ budget on batched $4\text{K}$-context decoding
($B{=}64$), we independently ablate both properties from the same CANest
baseline ($2{,}126.8$ tokens/s). Relative to this baseline, replacing shared
incremental execution with independent per-level full prefixes drops
throughput to $1{,}629.6$ tokens/s ($-23.4\%$), whereas replacing contiguous
slicing with indexed weight access drops it to $719.2$ tokens/s
($-66.2\%$). Thus, both properties contribute substantially: contiguous
weight layout drives the larger speedup, while shared incremental execution
adds a further gain by avoiding redundant base-prefix computation. To quantify the remaining cost of dynamic routing, we compare
against matched static execution, which fixes per-layer widths without
online FFN routing or token grouping, serving as a practical zero-routing
ceiling. On forward passes ($B{=}256$, $S{=}1024$) at the $60\%$ budget,
CANest retains $96.7\%$ of matched static throughput
($27{,}259$ vs.\ $28{,}196$ tokens/s), trading a $3.3\%$ throughput gap
for $+7.8$ points higher five-task accuracy over static per-layer prefixes
($66.45\%$ vs.\ $58.67\%$, Section~\ref{subsec:ablations}; $50\%$ and
additional runtime ablations in Appendix~\ref{app:runtime_details}).

\subsection{Ablation Studies}
\label{subsec:ablations}
\label{sec:ablation}

We ablate ordering, conversion, and policy design on LLaMA-3 8B (complete
per-level and per-task tables appear in Appendix~\ref{app:ablation_details}).

\paragraph{Ordering and fusable conversion.}
We replace FCG with four prefix-independent channel rankings: \emph{Act-Rate}
(activation frequency), \emph{Energy} (mean squared activation),
\emph{WANDA}~\cite{wanda} (weight--activation saliency), and
\emph{Fluctuation} (activation variance; FLAP~\cite{flap}). Without low-rank
repair ($\Delta W$), all narrow prefixes collapse (PPL $>2{,}600$ at
$r{=}0.25$). After fusable conversion, FCG achieves the lowest PPL at every
pruned ratio, reaching $73.2$ at $r{=}0.25$ versus $105.6$--$172.0$ for
other rankings. Thus, low-rank repair makes narrow prefixes viable, while
prefix-conditioned ordering preserves quality across widths.

\paragraph{Conversion objective and gradient handling.}
Table~\ref{tab:abl_pcgrad} compares conversion objectives (avg.-pruned/full
PPL). Split repair (module-specific low-rank settings with full-width anchoring and
$\mathcal{L}_{\mathrm{local}}$) improves over naive joint training
(sampled-level KL only) from $28.00/6.82$ to $26.27/5.99$, whereas stronger
anchors reach $5.92$ full PPL at the cost of pruned levels ($27.25$).
Projecting only conflicting components of the sampled-prefix gradient,
HP-PCGrad on split repair resolves this trade-off at $24.98/5.98$.

\begin{table}[t]
\caption{Fusable-conversion objectives on LLaMA-3 8B (PPL). \emph{Avg.\ pruned}
averages all pruned levels; \emph{Full} is at $r_K{=}1$.}
\label{tab:abl_pcgrad}
\centering
\footnotesize
\setlength{\tabcolsep}{6pt}
\begin{tabular}{@{}l r r@{}}
\toprule
Strategy & Avg.\ pruned PPL $\downarrow$ & Full PPL $\downarrow$ \\
\midrule
Naive joint & 28.00 & 6.82 \\
Split repair & 26.27 & 5.99 \\
Split + strong anchors & 27.25 & \textbf{5.92} \\
\textbf{HP-PCGrad (CANest)} & \textbf{24.98} & 5.98 \\
\bottomrule
\end{tabular}
\vskip -0.1in
\end{table}

\begin{table}[t]
\caption{End-to-end component ablation on LLaMA-3 8B near the $60\%$ FLOP
budget, measured under hard selections.}
\label{tab:abl_e2e}
\centering
\footnotesize
\setlength{\tabcolsep}{3.4pt}
\begin{tabular}{@{}l l r r@{}}
\toprule
Group & Variant & FLOPs (\%) & Avg.\ Acc.\ $\uparrow$ \\
\midrule
Ordering  & Act-Rate                   & 59.84 & 63.75 \\
          & Fluctuation                & 60.61 & 64.71 \\
          & Individual gain            & 59.96 & 64.68 \\
\addlinespace[1.5pt]
Repair    & Policy w/o $\Delta W$      & 60.89 & 63.59 \\
          & Dual-anchor repair         & 59.03 & 65.21 \\
          & Symmetric PCGrad           & 59.84 & 65.59 \\
\addlinespace[1.5pt]
Policy    & Uniform prefix ($r{=}0.625$)& 62.50 & 56.54 \\
\addlinespace[1.5pt]
Attention & FFN-only (dense attn)      & 60.48 & 59.32 \\
          & Prompt-cond.\ attn         & 59.33 & 64.21 \\
\addlinespace[1.5pt]
FFN       & Joint static (Attn+FFN)    & 60.08 & 58.89 \\
\midrule
\textbf{Full} & \textbf{CANest}        & \textbf{59.26} & \textbf{66.45} \\
\bottomrule
\end{tabular}
\vskip -0.1in
\end{table}

\paragraph{End-to-end component ablation.}
Table~\ref{tab:abl_e2e} ablates each component near $60\%$ FLOPs (details
in Appendix~\ref{app:ablation_details}); CANest reaches the highest
accuracy ($66.45\%$) at $59.26\%$ FLOPs. Replacing FCG with Act-Rate
($63.75\%$), Fluctuation ($64.71\%$), or \emph{Individual gain}
($64.68\%$---one-shot ranking by standalone reconstruction gain
$\Delta_m(j\mid\emptyset)$ without residual updates) drops accuracy
by $1.74$--$2.70$ points, isolating FCG's prefix-conditioned interaction.
Removing $\Delta W$ lowers accuracy to $63.59\%$ ($67.41\%$ at $70\%$), yet
without repair CANest still beats reproduced ($+4.57$/$+5.37$),
LoRA-repaired ($+1.65$/$+2.90$), and published ToMoE ($+1.42$/$+0.74$
points; Appendix~\ref{app:full_main}). After identical policy training, unprojected
dual-anchor repair ($65.21\%$; split repair $65.26\%$ at $60.87\%$ FLOPs) and
symmetric PCGrad ($65.59\%$) still trail HP-PCGrad by $1.24$, $1.19$, and
$0.86$ points, validating both conflict projection and asymmetric protection.
A uniform prefix ($r{=}0.625$) falls to $56.54\%$; dense attention (FFN-only)
drops to $59.32\%$ by forcing narrower FFNs; and prompt-conditioned attention
trails by $2.24$ points ($64.21\%$). Finally, jointly learned static per-layer
attention and FFN prefixes drop $7.56$ points to $58.89\%$ (fixed-attention
static FFN: $58.67\%$), confirming the value of token-adaptive FFN routing.

\section{Conclusion}

We introduced CANest, a lightweight post-training framework for multi-budget
adaptive LLM inference. Integrating prefix-conditioned ordering, fusable
low-rank conversion with HP-PCGrad, and budget-specific attention scheduling
with token-adaptive FFN routing, CANest turns a dense model into one shared
prefix-nested backbone over contiguous slices.
Across LLaMA-2, LLaMA-3, and Qwen-2.5, CANest gains up to $5.2$ points over
LoRA-repaired dense-to-MoE baselines at matched active-parameter ratios. On
LLaMA-3 8B vs.\ dense, it delivers up to $1.48\times$/$1.74\times$ forward
throughput and $60\%$/$52\%$ K/V-cache memory at $60\%$/$50\%$ budgets, plus
$1.41$--$1.44\times$ single-request ($2\text{K}$--$8\text{K}$) and up to
$1.68\times$ high-concurrency decoding speedups at $50\%$.
These results show that structuring the active set, not merely shrinking it,
is key to practical adaptive speedup.

{\setlength{\bibsep}{3.5pt plus 0.5pt}
\bibliography{references}
\bibliographystyle{preprint}}

\clearpage
\appendix

\section{MMLU Results}
\label{app:mmlu_results}

\paragraph{Evaluation protocol.}
We evaluate LLaMA-3 8B on MMLU~\cite{mmlu} using the 5-shot protocol in
LM-Evaluation-Harness~\cite{lmeval}. For CANest, gate statistics are enabled
during evaluation with batch size $12$, and the reported active-parameter
ratios are measured directly on MMLU rather than taken from the five-task
evaluation.

\paragraph{Main comparison.}
Table~\ref{tab:app_mmlu_main} compares CANest with the dense model and the
LoRA-repaired baseline reproductions CMoE+LoRA and ToMoE+LoRA.

At full width ($r_K{=}1$), the converted CANest backbone retains $64.44\%$
MMLU accuracy versus $65.32\%$ for the dense model. At $59.32\%$ active
parameters, CANest achieves $39.27\%$ MMLU accuracy, outperforming ToMoE+LoRA
($32.81\%$) by $6.46$ points and exceeding CMoE+LoRA ($38.56\%$) by $0.71$
points while using $5.34$ percentage points fewer active parameters
($59.32\%$ vs.\ $64.66\%$, as CMoE leaves attention dense). At $68.42\%$
active parameters, CANest reaches $48.95\%$, outperforming ToMoE+LoRA
($38.11\%$) by $10.84$ points and CMoE+LoRA ($45.51\%$) by $3.44$ points
while using $6.34$ percentage points fewer active parameters ($68.42\%$ vs.\
$74.76\%$). These results show that CANest preserves stronger broad-domain
knowledge than the conversion baselines at lower active capacity.

\begin{table}[ht]
\caption{LLaMA-3 8B 5-shot MMLU accuracy. CANest active-parameter ratios
are measured directly on MMLU; CMoE+LoRA and ToMoE+LoRA include low-rank
repair under the shared protocol.}
\label{tab:app_mmlu_main}
\centering
\footnotesize
\setlength{\tabcolsep}{1.2pt}
\begin{tabular}{@{}l l r r@{}}
\toprule
Method & Config. & Act.\ Params (\%) & MMLU (\%) \\
\midrule
Dense & Full model & 100.0 & 65.32 \\
CANest & Full width ($r_K{=}1$) & 100.0 & 64.44 \\
\midrule
CMoE+LoRA & S5A4E16 & 64.66 & 38.56 \\
ToMoE+LoRA & 60\% budget & 60.0 & 32.81 \\
CANest & Main setting & 59.32 & \textbf{39.27} \\
\midrule
CMoE+LoRA & S6A5E16 & 74.76 & 45.51 \\
ToMoE+LoRA & 70\% budget & 70.0 & 38.11 \\
CANest & Main setting & 68.42 & \textbf{48.95} \\
\bottomrule
\end{tabular}
\end{table}

\section{Additional Runtime Results}
\label{app:runtime_details}

\subsection{Matched Runtime Settings}

Unless noted otherwise, inference benchmarks run on FP16 LLaMA-3 8B on a
single NVIDIA RTX PRO 6000 GPU using native RMSNorm, with warm-up executions
excluded (Section~\ref{app:cross_gpu} extends the evaluation to RTX 5090 and
H100 80GB). Forward
benchmarks in Table~\ref{tab:efficiency} ($S{=}1024$, $B\in\{128,256\}$)
execute the decoder body with \texttt{use\_cache=False} and no CUDA Graphs.
Cached-decode regimes generate $G{=}64$ tokens using SDPA and preallocated
K/V caches: small- and medium-batch decoding ($B{=}1$ across
$2\text{K}$--$8\text{K}$ prompts and $S{=}4096$ at $B\in\{16,32,64\}$)
enables CUDA Graphs, while high-concurrency short-context decoding
($S{=}32$, $B\in\{1536,4608\}$) runs without CUDA Graphs. Within each regime,
Dense, ToMoE+LoRA (using the exact same weight-merged checkpoints evaluated in
Table~\ref{tab:main}, with no extra inference branches), and CANest use
identical settings, including dedicated kernels for ToMoE+LoRA under shared
weight storage.

\subsection{Full-Width Runtime Control}

To confirm that CANest's speedups stem from prefix-nested compute and memory
reduction rather than Triton kernel-implementation differences,
Table~\ref{tab:app_full_ctrl} compares the native dense model against
\emph{Full ctrl.}, which executes CANest's Triton runtime at full width
($r_K{=}1$) in paired runs under matched settings (full-model forward at
$S{=}1024$ including input embedding and final-token LM-head, and
high-concurrency decode at $S{=}32, G{=}64$, with
\texttt{expandable\_segments} enabled for both at $B{=}4608$). At full
width, Full ctrl.\ matches native dense throughput within $0.5\%$ for
forward execution and $1.4\%$ for decoding across all tested batch sizes,
ruling out kernel-implementation artifacts and confirming negligible
full-width overhead.

\begin{table}[ht]
\caption{Full-width runtime control on FP16 LLaMA-3 8B (paired runs on one
NVIDIA RTX PRO 6000 GPU). \emph{Full ctrl.} executes CANest's Triton
runtime at $r_K{=}1$ under the exact same path as native Dense.}
\label{tab:app_full_ctrl}
\centering
\small
\setlength{\tabcolsep}{4.0pt}
\begin{tabular}{@{}l r r r@{}}
\toprule
Regime & Batch & Full ctrl.\ / Dense & Rel.\ $\Delta$ \\
\midrule
Forward ($S{=}1024$) & 64 & $1.001\times$ & $+0.10\%$ \\
 & 128 & $1.005\times$ & $+0.46\%$ \\
 & 256 & $1.003\times$ & $+0.32\%$ \\
\midrule
Decode ($S{=}32, G{=}64$) & 1{,}536 & $1.013\times$ & $+1.33\%$ \\
 & 3{,}072 & $0.994\times$ & $-0.60\%$ \\
 & 4{,}608 & $0.988\times$ & $-1.24\%$ \\
\bottomrule
\end{tabular}
\end{table}

\subsection{Forward Latency Breakdown}

Table~\ref{tab:app_latency_breakdown} reports the component-wise forward
latency breakdown underlying Figure~\ref{fig:system_compare}(d) at
$B{=}128, S{=}1024$, normalized to Dense total latency ($100\%$). CANest
keeps routing and gather/scatter overhead at $1.6\%$ of dense latency at
both budgets, compared to $9.9\%$--$10.2\%$ for ToMoE+LoRA.

\begin{table}[ht]
\caption{Forward latency breakdown at $B{=}128, S{=}1024$ (\% of Dense total
latency; corresponds to Figure~\ref{fig:system_compare}(d)).}
\label{tab:app_latency_breakdown}
\centering
\footnotesize
\setlength{\tabcolsep}{1.8pt}
\begin{tabular}{@{}l r r r r r@{}}
\toprule
Method & FFN & Attn & Others & Overhead & Total \\
\midrule
Dense ($100\%$)      & 57.4\% & 22.1\% & 20.5\% &  0.0\% & 100.0\% \\
ToMoE+LoRA ($60\%$)  & 53.2\% & 19.5\% & 19.3\% & 10.2\% & 102.1\% \\
CANest ($60\%$)      & 34.3\% & 13.7\% & 17.5\% &  1.6\% &  67.1\% \\
ToMoE+LoRA ($50\%$)  & 43.9\% & 18.9\% & 18.6\% &  9.9\% &  91.2\% \\
CANest ($50\%$)      & 27.8\% & 11.9\% & 17.0\% &  1.6\% &  58.2\% \\
\bottomrule
\end{tabular}
\end{table}

\subsection{High-Concurrency Decode Latency and Memory}

Table~\ref{tab:app_decode_memory} separates prefill time, decode time, peak
allocated memory, and K/V-cache storage for high-concurrency decoding
($S{=}32, G{=}64$, median of timed runs after warm-up; peak memory is
maximum allocated memory during timed execution). At $B{=}4608$, CANest cuts
peak allocated memory by $26.6\%$ ($21.04$ GiB) at $60\%$ and $32.1\%$
($25.48$ GiB) at $50\%$, while reducing K/V-cache storage to $59.77\%$ and
$51.95\%$ of dense, respectively (matching Figure~\ref{fig:system_compare}(c)),
and runs $1.48\times$/$1.68\times$ faster in decode than Dense (vs.\
$0.57\times$/$0.64\times$ for ToMoE+LoRA).

\begin{table}[ht]
\caption{High-concurrency decode latency and memory ($S{=}32, G{=}64$, FP16
LLaMA-3 8B). Times are medians of timed runs; Peak is peak allocated GPU
memory excluding warm-up.}
\label{tab:app_decode_memory}
\centering
\footnotesize
\setlength{\tabcolsep}{1.8pt}
\begin{tabular}{@{}r l r r r r r@{}}
\toprule
Batch & Method & Pref. & Dec. & Peak & KV & KV \\
 & & (s) & (s) & (GiB) & (GiB) & (\%) \\
\midrule
1{,}536 & Dense           &  3.531 &  6.187 & 37.40 & 18.00 & 100.0 \\
        & ToMoE+LoRA 60\% &  3.607 & 11.811 & 32.00 & 14.72 &  81.8 \\
        & CANest 60\%     &  2.943 &  4.366 & 30.39 & 10.76 &  59.8 \\
        & ToMoE+LoRA 50\% &  3.292 & 10.616 & 29.98 & 13.85 &  77.0 \\
        & CANest 50\%     &  2.674 &  3.921 & 28.78 &  9.35 &  52.0 \\
\midrule
4{,}608 & Dense           & 10.603 & 17.492 & 79.26 & 54.00 & 100.0 \\
        & ToMoE+LoRA 60\% & 10.660 & 30.821 & 67.50 & 44.15 &  81.8 \\
        & CANest 60\%     &  9.390 & 11.853 & 58.22 & 32.27 &  59.8 \\
        & ToMoE+LoRA 50\% &  9.670 & 27.409 & 63.74 & 41.55 &  77.0 \\
        & CANest 50\%     &  8.517 & 10.416 & 53.78 & 28.05 &  52.0 \\
\bottomrule
\end{tabular}
\end{table}

\subsection{Runtime Ablations and Matched Static Execution}

Tables~\ref{tab:app_kernel_ablation} and~\ref{tab:app_static_ceiling} extend
the Section~\ref{subsec:efficiency} runtime ablations to both $60\%$ and
$50\%$ budgets (with each ablation block measured within one paired sweep).
Across both budgets on $4\text{K}$ decoding ($B{=}64$), replacing shared
incremental execution with per-level independent full prefixes reduces
throughput by $19.0\%$--$23.4\%$, whereas replacing contiguous slicing with
indexed weight access reduces it by $66.1\%$--$66.2\%$. Relative to matched
static execution without online FFN routing, CANest retains $94.2\%$--$96.7\%$
of forward throughput ($B{=}256, S{=}1024$) and $94.5\%$--$94.6\%$ of
high-concurrency decode throughput ($B{=}4608, S{=}32$).

\paragraph{Why prefix nesting enables both gains.}
Organizing active FFN channels into a single strictly nested ordering
$R_1 \subset \cdots \subset R_K$ guarantees both contiguous weight access
and cross-level incremental reuse within a single shared weight layout.
General non-nested expert routing, such as ToMoE and the routed experts of
CMoE, does not provide this structural guarantee and typically faces a
trade-off between indexed weight access and additional weight
materialization:
(i)~\emph{Shared incremental execution ($-19.0\%$--$23.4\%$ when removed).}
Because every wider prefix strictly contains all narrower ones, tokens
routed to level $k$ share the same base $R_1$ and intermediate increments
$\Delta R_2,\ldots,\Delta R_k$. In batched execution, the runtime therefore
runs a shared full-batch FFN computation for $R_1$ and accumulates each
disjoint slice $\Delta R_k$ over the coalesced active set
$\mathcal{T}_k = \{i \mid k_i \ge k\}$, avoiding redundant processing of
overlapping prefixes across routing groups and improving weight reuse.
Executing each level as an independent full prefix---or executing distinct
non-nested routed subsets separately---splits tokens into smaller buckets
and reprocesses overlapping channels across groups, reducing opportunities
for weight reuse and efficient batched computation.
(ii)~\emph{Contiguous weight layout without duplication ($-66.1\%$--$66.2\%$
when removed).}
Because offline FCG permutation orders channels once into one shared layout,
every prefix $R_k$ and increment $\Delta R_k$ spans a contiguous slice of
rows in $W_{\mathrm{gate}}/W_{\mathrm{up}}$ and columns in
$W_{\mathrm{down}}$. Triton kernels thus access shared weights directly via
regular pointer offsets without index indirection or per-expert weight
replication. To isolate the benefit of contiguous access, we randomly
permute the physical channel layout while preserving the logical prefixes
and token routing. The resulting indexed accesses introduce additional index
loads and address calculations and disrupt memory coalescing, reducing
throughput by $66.1\%$--$66.2\%$ (Table~\ref{tab:app_kernel_ablation}).

\begin{table}[ht]
\caption{Independent runtime-mechanism ablations on batched $4\text{K}$
decoding ($B{=}64, S{=}4096$). Within each budget, all three variants run in
the same paired ablation sweep at matched FLOPs.}
\label{tab:app_kernel_ablation}
\centering
\footnotesize
\setlength{\tabcolsep}{2.2pt}
\begin{tabular}{@{}c l r r@{}}
\toprule
Budget & Variant & Tok/s & Rel.\ $\Delta$ \\
\midrule
60\% & \textbf{CANest (shared + contiguous)} & \textbf{2{,}126.8} & -- \\
 & Indep.\ full prefixes (contiguous) & 1{,}629.6 & $-23.4\%$ \\
 & Indexed weight access (shared) & 719.2 & $-66.2\%$ \\
\midrule
50\% & \textbf{CANest (shared + contiguous)} & \textbf{2{,}452.8} & -- \\
 & Indep.\ full prefixes (contiguous) & 1{,}985.7 & $-19.0\%$ \\
 & Indexed weight access (shared) & 832.4 & $-66.1\%$ \\
\bottomrule
\end{tabular}
\end{table}

\begin{table}[ht]
\caption{CANest throughput versus matched static execution (zero online FFN
routing or token grouping at matched per-layer FLOPs).}
\label{tab:app_static_ceiling}
\centering
\footnotesize
\setlength{\tabcolsep}{2.2pt}
\begin{tabular}{@{}l c r r r@{}}
\toprule
Regime & Budget & CANest & Static & Ret. \\
\midrule
Fwd ($B{=}256, S{=}1024$) & 60\% & 27{,}259 & 28{,}196 & 96.7\% \\
HC ($B{=}4608, S{=}32$)   & 60\% & 24{,}882 & 26{,}310 & 94.6\% \\
Fwd ($B{=}256, S{=}1024$) & 50\% & 31{,}430 & 33{,}355 & 94.2\% \\
HC ($B{=}4608, S{=}32$)   & 50\% & 28{,}314 & 29{,}946 & 94.5\% \\
\bottomrule
\end{tabular}
\end{table}

\subsection{Cross-GPU Generalization and Extended Workloads}
\label{app:cross_gpu}

To verify that CANest's runtime gains generalize beyond RTX PRO 6000, we
benchmark FP16 LLaMA-3 8B on NVIDIA RTX 5090 and NVIDIA H100 80GB GPUs under
matched per-workload settings. Table~\ref{tab:app_cross_gpu_summary}
summarizes speedups relative to Dense across all three GPUs, two budgets
($50\%$, $60\%$), and four shared workloads ($24$ configurations in total);
on RTX PRO 6000, the shared Forward $B{=}64$ column uses a dedicated
matched-input-pool run without affecting Table~\ref{tab:efficiency}. CANest
reaches at least $1.25\times$ dense throughput on every tested point
($1.25$--$1.78\times$). Table~\ref{tab:app_cross_gpu_raw} reports full raw
throughputs on RTX 5090 and H100 80GB (including Forward $B{=}128$ on H100),
along with the additional $8\text{K}$-context batched decode workload
($B{=}16$) on RTX PRO 6000. On H100 80GB, ToMoE+LoRA falls below Dense on every
tested workload ($0.33$--$0.69\times$), whereas CANest sustains
$1.25$--$1.55\times$.

\begin{table}[ht]
\caption{Cross-GPU speedup summary of CANest over Dense on FP16 LLaMA-3 8B
across three GPU architectures and four shared workloads ($24/24$ points
$\ge 1.25\times$). RTX PRO 6000 Forward $B{=}64$ uses a dedicated
matched-input-pool run.}
\label{tab:app_cross_gpu_summary}
\centering
\footnotesize
\setlength{\tabcolsep}{3.0pt}
\begin{tabular}{@{}l c r r r r@{}}
\toprule
GPU & Budget & Fwd B64 & B1 4K & B1 8K & B16 4K \\
\midrule
RTX PRO 6000 & 50\% & 1.69$\times$ & 1.44$\times$ & 1.42$\times$ & 1.50$\times$ \\
             & 60\% & 1.48$\times$ & 1.29$\times$ & 1.27$\times$ & 1.35$\times$ \\
\midrule
RTX 5090     & 50\% & 1.78$\times$ & 1.45$\times$ & 1.44$\times$ & 1.49$\times$ \\
             & 60\% & 1.53$\times$ & 1.31$\times$ & 1.28$\times$ & 1.35$\times$ \\
\midrule
H100 80GB    & 50\% & 1.55$\times$ & 1.34$\times$ & 1.30$\times$ & 1.40$\times$ \\
             & 60\% & 1.32$\times$ & 1.27$\times$ & 1.25$\times$ & 1.32$\times$ \\
\bottomrule
\end{tabular}
\end{table}

\begin{table*}[t]
\caption{Raw inference throughput (tokens/s, with speedup relative to Dense
in parentheses) on FP16 LLaMA-3 8B across RTX 5090, H100 80GB, and the
additional $8\text{K}$-context batched decode workload on RTX PRO 6000.}
\label{tab:app_cross_gpu_raw}
\centering
\footnotesize
\setlength{\tabcolsep}{4.0pt}
\begin{tabular}{@{}l l r r r r r@{}}
\toprule
GPU & Workload & Dense & ToMoE+LoRA 60\% & \textbf{CANest 60\%} & ToMoE+LoRA 50\% & \textbf{CANest 50\%} \\
\midrule
RTX 5090 & Fwd $B{=}64$ ($S{=}1024$) & 12{,}378 & 12{,}726 (1.03$\times$) & \textbf{18{,}946 (1.53$\times$)} & 14{,}410 (1.16$\times$) & \textbf{22{,}002 (1.78$\times$)} \\
 & Decode $B{=}1$, $4\text{K}$ & 86.4 & 81.6 (0.94$\times$) & \textbf{112.8 (1.31$\times$)} & 88.1 (1.02$\times$) & \textbf{125.7 (1.45$\times$)} \\
 & Decode $B{=}1$, $8\text{K}$ & 84.1 & 78.0 (0.93$\times$) & \textbf{107.6 (1.28$\times$)} & 84.1 (1.00$\times$) & \textbf{120.7 (1.44$\times$)} \\
 & Decode $B{=}16$, $4\text{K}$ & 762.8 & 302.0 (0.40$\times$) & \textbf{1{,}026.6 (1.35$\times$)} & 316.8 (0.42$\times$) & \textbf{1{,}133.3 (1.49$\times$)} \\
\midrule
H100 80GB & Fwd $B{=}64$ ($S{=}1024$) & 29{,}257 & 17{,}228 (0.59$\times$) & \textbf{38{,}504 (1.32$\times$)} & 19{,}729 (0.67$\times$) & \textbf{45{,}356 (1.55$\times$)} \\
 & Fwd $B{=}128$ ($S{=}1024$) & 29{,}251 & 17{,}617 (0.60$\times$) & \textbf{38{,}637 (1.32$\times$)} & 20{,}229 (0.69$\times$) & \textbf{45{,}426 (1.55$\times$)} \\
 & Decode $B{=}1$, $4\text{K}$ & 120.8 & 71.6 (0.59$\times$) & \textbf{153.6 (1.27$\times$)} & 79.8 (0.66$\times$) & \textbf{161.3 (1.34$\times$)} \\
 & Decode $B{=}1$, $8\text{K}$ & 118.5 & 69.6 (0.59$\times$) & \textbf{148.2 (1.25$\times$)} & 77.3 (0.65$\times$) & \textbf{153.9 (1.30$\times$)} \\
 & Decode $B{=}16$, $4\text{K}$ & 1{,}026.1 & 333.5 (0.33$\times$) & \textbf{1{,}358.9 (1.32$\times$)} & 359.4 (0.35$\times$) & \textbf{1{,}434.5 (1.40$\times$)} \\
\midrule
RTX PRO 6000 & Decode $B{=}16$, $8\text{K}$ & 571.6 & 213.7 (0.37$\times$) & \textbf{794.2 (1.39$\times$)} & 226.6 (0.40$\times$) & \textbf{887.6 (1.55$\times$)} \\
\bottomrule
\end{tabular}
\end{table*}

\section{Complete Ablation Tables}
\label{app:ablation_details}

This section reports the complete per-level and per-task results underlying
the ablation studies in the main paper. Unless stated otherwise, experiments use
LLaMA-3 8B~\cite{llama3}. Task averages use acc-norm for ARC-Easy and
ARC-Challenge~\cite{arc}, PIQA~\cite{piqa}, and
HellaSwag~\cite{hellaswag}, and acc for WinoGrande~\cite{winogrande}, as
implemented in LM-Evaluation-Harness~\cite{lmeval}.

\subsection{Ordering and Fusable Conversion}

Tables~\ref{tab:app_ordering_raw} and
\ref{tab:app_ordering_repaired} compare FCG with Act-Rate, Energy,
WANDA~\cite{wanda}, and Fluctuation following FLAP~\cite{flap}, before and
after fusable low-rank conversion. Before conversion, all orderings collapse
at aggressive ratios, with PPL exceeding $2600$ at $r=0.25$. After
conversion, FCG achieves the lowest PPL at every pruned ratio.

\begin{table}[ht]
\caption{Raw-prefix PPL before fusable conversion on LLaMA-3 8B
(lower is better).}
\label{tab:app_ordering_raw}
\centering
\small
\setlength{\tabcolsep}{1.8pt}
\begin{tabular}{@{}c r r r r r@{}}
\toprule
Ratio & FCG & Act-Rate & Energy & WANDA & Fluct. \\
\midrule
0.250 & 4903.38 & 2705.69 & 2638.84 & 2668.84 & 2747.03 \\
0.375 & 1226.65 & 9023.30 & 1437.11 & 1614.19 & 1666.56 \\
0.500 & 151.62  & 6223.03 & 479.96  & 634.27  & 478.65 \\
0.625 & 73.12   & 173.38  & 230.96  & 254.06  & 189.88 \\
0.750 & 16.26   & 18.15   & 59.23   & 53.86   & 70.81 \\
0.875 & 8.56    & 9.15    & 8.95    & 9.04    & 16.10 \\
1.000 & 5.72    & 5.72    & 5.72    & 5.72    & 5.72 \\
\bottomrule
\end{tabular}
\end{table}

\begin{table}[ht]
\caption{Per-level PPL after fusable conversion on LLaMA-3 8B
(lower is better).}
\label{tab:app_ordering_repaired}
\centering
\small
\setlength{\tabcolsep}{1.8pt}
\begin{tabular}{@{}c r r r r r@{}}
\toprule
Ratio & FCG & Act-Rate & Energy & WANDA & Fluct. \\
\midrule
0.250 & \textbf{73.15} & 105.64 & 128.04 & 172.03 & 130.29 \\
0.375 & \textbf{29.92} & 48.93  & 42.94  & 67.29  & 37.74 \\
0.500 & \textbf{17.24} & 24.18  & 19.18  & 22.30  & 19.08 \\
0.625 & \textbf{12.47} & 13.75  & 13.24  & 13.47  & 13.46 \\
0.750 & \textbf{9.48}  & 9.80   & 10.37  & 10.35  & 10.36 \\
0.875 & \textbf{7.58}  & 7.84   & 7.62   & 7.61   & 7.88 \\
1.000 & \textbf{5.98}  & 6.01   & 6.00   & 6.00   & 6.00 \\
\bottomrule
\end{tabular}
\end{table}

\subsection{Conversion Objectives and Gradient Projection}

\paragraph{Conversion objectives and asymmetric gradient projection.}
Table~\ref{tab:app_conversion_objectives} compares conversion objectives and
gradient-projection strategies across all $K{=}7$ prefix levels. Optimizing
sampled-prefix KL alone (\emph{Naive}) causes noticeable full-width drift
($5.72 \to 6.82$ PPL) while still leaving narrower prefixes degraded ($80.82$
at $r{=}0.250$, $37.01$ at $r{=}0.375$, and $28.00$ average pruned PPL).
Introducing module-specific low-rank parameterization, full-width anchoring
($r_K{=}1$), and local reconstruction (\emph{Split}) restores full-width
fidelity ($5.99$) and improves every pruned level ($26.27$ average pruned
PPL). Simply increasing anchor weights (\emph{Strong}) moves full-width PPL
slightly closer to the dense model ($5.92$) at the cost of systematically
hurting narrower widths ($82.99$ at $r{=}0.250$, $33.39$ at $r{=}0.375$, and
$27.25$ average pruned PPL), confirming that scalar loss reweighting only
shifts along the conflict trade-off rather than resolving it.

Table~\ref{tab:app_conversion_objectives} also compares against standard
symmetric PCGrad~\cite{pcgrad} (\emph{Sym.}), which mutually projects both
the anchor gradient $g_{\mathrm{prot}}$ and the sampled-prefix gradient
$g_{\mathrm{samp}}$ whenever they conflict
($g_{\mathrm{samp}}^\top g_{\mathrm{prot}} < 0$). Because symmetric projection
attenuates conflicting components in both directions, it underperforms even
unprojected Split repair at narrow widths ($82.44$ vs.\ $79.45$ at
$r{=}0.250$; $26.75$ vs.\ $26.27$ average pruned PPL) without improving
full-width fidelity ($5.99$). At $r{=}0.750$ and $r{=}0.875$, symmetric
PCGrad yields slightly lower PPL than HP-PCGrad, by $0.02$ and $0.01$,
respectively. HP-PCGrad matches the
asymmetric role of the two objectives: keeping the anchor gradient
$g_{\mathrm{prot}}$ intact while projecting only $g_{\mathrm{samp}}$ protects
high-capacity fidelity ($5.98$ full PPL) while yielding the lowest PPL across
all aggressive widths ($73.15$ at $r{=}0.250$, $29.92$ at $r{=}0.375$, and
$24.98$ average pruned PPL---improving by $1.29$ over Split and $1.77$ over
symmetric PCGrad).

\begin{table}[ht]
\caption{Fusable-conversion objectives and gradient projection on LLaMA-3 8B
(PPL; lower is better). Strong denotes split repair with stronger anchors;
Sym.\ denotes standard symmetric PCGrad~\cite{pcgrad}; HP-PCGrad denotes
High-Protected PCGrad.}
\label{tab:app_conversion_objectives}
\centering
\footnotesize
\setlength{\tabcolsep}{2.2pt}
\begin{tabular}{@{}l r r r r r@{}}
\toprule
Metric & Naive & Split & Strong & Sym. & HP-PCGrad \\
\midrule
Avg.\ pruned & 28.00 & 26.27 & 27.25 & 26.75 & \textbf{24.98} \\
Full         & 6.82  & 5.99  & \textbf{5.92} & 5.99  & 5.98 \\
$r=0.250$    & 80.82 & 79.45 & 82.99 & 82.44 & \textbf{73.15} \\
$r=0.375$    & 37.01 & 30.76 & 33.39 & 31.01 & \textbf{29.92} \\
$r=0.500$    & 18.47 & 17.44 & 17.39 & 17.45 & \textbf{17.24} \\
$r=0.625$    & 13.36 & 12.62 & 12.58 & 12.55 & \textbf{12.47} \\
$r=0.750$    & 10.21 & 9.59  & 9.53  & \textbf{9.46} & 9.48 \\
$r=0.875$    & 8.15  & 7.77  & 7.63  & \textbf{7.57} & 7.58 \\
\bottomrule
\end{tabular}
\end{table}

\subsection{End-to-End Component Ablations}

\begin{table*}[t]
\caption{Complete five-task breakdown for the end-to-end component ablations
in Table~\ref{tab:abl_e2e} (plus Split repair and fixed-attention static FFN)
on LLaMA-3 8B near the $60\%$ FLOP budget. FLOP ratios and task accuracies
are measured under hard selections.}
\label{tab:app_policy_components}
\centering
\footnotesize
\renewcommand{\arraystretch}{0.92}
\setlength{\tabcolsep}{4.5pt}
\begin{tabular}{@{}l l r | c c c c c | c@{}}
\toprule
Group & Variant & FLOPs (\%) & ARC-e & ARC-c & PIQA & WinoG. & HellaS. & Average \\
\midrule
Ordering  & Act-Rate                    & 59.84 & 70.79 & 41.81 & 77.80 & 62.98 & 65.35 & 63.75 \\
          & Fluctuation                 & 60.61 & 71.51 & 43.94 & 76.82 & 65.11 & 66.16 & 64.71 \\
          & Individual gain             & 59.96 & 71.63 & 43.52 & 78.18 & 63.38 & 66.71 & 64.68 \\
\addlinespace[1pt]
Repair    & Policy w/o $\Delta W$       & 60.89 & 67.63 & 40.96 & 76.12 & 67.09 & 66.16 & 63.59 \\
          & Split repair                & 60.87 & 73.61 & 42.66 & 77.53 & 64.33 & 68.17 & 65.26 \\
          & Dual-anchor repair          & 59.03 & 73.48 & 44.45 & \textbf{78.51} & 62.12 & 67.50 & 65.21 \\
          & Symmetric PCGrad            & 59.84 & 73.57 & 43.34 & 78.24 & 65.51 & 67.31 & 65.59 \\
\addlinespace[1pt]
Policy    & Uniform prefix ($r{=}0.625$) & 62.50 & 59.85 & 33.62 & 71.87 & 60.30 & 57.04 & 56.54 \\
\addlinespace[1pt]
Attention & FFN-only (dense attn)       & 60.48 & 61.15 & 34.98 & 73.18 & \textbf{67.88} & 59.40 & 59.32 \\
          & Prompt-cond.\ attn          & 59.33 & 70.12 & 41.72 & 77.26 & 65.51 & 66.42 & 64.21 \\
\addlinespace[1pt]
FFN       & Static FFN (fixed attn)     & 60.31 & 62.08 & 35.24 & 72.09 & 63.14 & 60.78 & 58.67 \\
          & Joint static (Attn+FFN)     & 60.08 & 61.62 & 34.90 & 72.36 & 64.25 & 61.35 & 58.89 \\
\midrule
\textbf{Full} & \textbf{CANest}         & 59.26 & \textbf{73.70} & \textbf{45.65} & 78.24 & 66.14 & \textbf{68.53} & \textbf{66.45} \\
\bottomrule
\end{tabular}
\vskip -0.1in
\end{table*}

\paragraph{Per-task breakdown of end-to-end ablations.}
Table~\ref{tab:app_policy_components} reports the complete five-task
breakdown for every end-to-end component ablation in Table~\ref{tab:abl_e2e},
together with Split repair and fixed-attention static FFN, near the $60\%$
FLOP budget. CANest achieves the highest score on three of the five benchmarks
(ARC-Easy, ARC-Challenge, and HellaSwag) and the highest overall average
($66.45\%$) at $59.26\%$ FLOPs ($59.18\%$ active parameters).

\emph{Ordering.} Replacing FCG with prefix-independent heuristics lowers
average accuracy by $2.70$ points for Act-Rate ($63.75\%$ at $59.84\%$ FLOPs)
and $1.74$ points for Fluctuation ($64.71\%$ at $60.61\%$ FLOPs). To further
separate FCG's reconstruction criterion from its sequential prefix
conditioning, we include an \emph{Individual gain} ablation built on the same
calibration data and reconstruction loss, which skips iterative residual
updates and scores every unit once against the empty prefix using
$\Delta_m(j\mid\emptyset) = \mathcal{E}_m(\emptyset) - \mathcal{E}_m(\{j\})$,
sorting units statically in a single pass before running the exact same
fusable conversion and policy training. Removing prefix interaction drops
end-to-end accuracy by $1.77$ points to $64.68\%$ despite slightly higher
compute ($59.96\%$ FLOPs, $59.26\%$ active parameters), nearly matching the
gap to Fluctuation ($-1.74$ points). This confirms that FCG's advantage stems
not merely from measuring reconstruction saliency, but from iteratively
discounting candidates redundant with the already selected prefix.

\emph{Conversion repair and HP-PCGrad.} Removing fusable low-rank repair
($\Delta W$) lowers average accuracy by $2.86$ points to $63.59\%$ despite
higher compute ($60.89\%$ FLOPs, $59.74\%$ active parameters; WikiText-2 PPL
rises from $11.82$ to $12.98$). Because the learned policy cushions raw-prefix
collapse by assigning wider prefixes to sensitive layers and tokens, this drop
is smaller than the uniform raw-prefix results in
Table~\ref{tab:app_ordering_raw} suggest; nevertheless, $\Delta W$ remains
essential across tasks. Isolating the conversion objective after identical
policy training, \emph{Split repair} (sampled level plus full-width anchor
$r_K{=}1$ and $\mathcal{L}_{\mathrm{local}}$, without a fixed high anchor or
projection) reaches $65.26\%$ at $60.87\%$ FLOPs ($-1.19$ points). Adding the
fixed high anchor $r_h{=}0.875$ without projection (\emph{Dual-anchor repair},
matching CANest's exact per-step objective) yields $65.21\%$ at $59.03\%$
FLOPs ($-1.24$ points), showing that dual anchoring alone does not resolve
cross-width conflict. Applying \emph{Symmetric PCGrad} to the same dual-anchor
objective recovers only part of the gap ($65.59\%$ at $59.84\%$ FLOPs, $-0.86$
points), whereas HP-PCGrad reaches $66.45\%$, confirming that both conflict
projection and its asymmetric protection of high-capacity anchors improve
end-to-end accuracy.

\emph{Policy, attention, and FFN adaptivity.} Replacing the learned policy
with a uniform prefix ($r{=}0.625$ for both attention and FFN) cuts average
accuracy by $9.91$ points to $56.54\%$ despite higher compute ($62.50\%$
FLOPs). Keeping attention dense (\emph{FFN-only}) forces narrower FFN prefixes
to stay near $60\%$ FLOPs ($60.48\%$), shrinking active parameters to
$54.41\%$, raising WikiText-2 PPL from $11.82$ to $18.92$, and dropping
average accuracy by $7.13$ points to $59.32\%$ (even though WinoGrande stays
slightly higher at $67.88\%$). Replacing token-adaptive FFN routing with
static per-layer FFN prefixes while holding CANest's attention schedule fixed
(\emph{Static FFN (fixed attn)}) degrades accuracy by $7.78$ points to
$58.67\%$ at $60.31\%$ FLOPs, with sharp drops on ARC-Easy ($-11.62$),
ARC-Challenge ($-10.41$), and HellaSwag ($-7.75$). Jointly re-learning
input-independent per-layer attention and FFN prefixes from scratch
(\emph{Joint static}) recovers only $0.22$ points to $58.89\%$ at $60.08\%$
FLOPs ($-7.56$ points vs.\ CANest), ruling out fixed-attention bias and
confirming the decisive value of token-level FFN adaptivity.

\section{Adaptation Cost and Flextron Comparison}
\label{app:adaptation_cost}

\paragraph{Adaptation-data cost.}
Table~\ref{tab:app_adaptation_cost} compares the post-training data required
by CANest and Flextron~\cite{flextron}. CANest uses $20.48$M token positions
for one shared fusable low-rank conversion and $10.24$M for each
budget-specific policy. Thus, supporting one budget requires $30.72$M token
positions, while supporting three budgets requires $51.2$M because the
converted backbone is shared. Flextron instead uses $93.6$B post-training
tokens to obtain one elastic model that supports multiple resource levels.

\begin{table}[htb]
\caption{Adaptation-data cost in token positions. CANest shares one
converted backbone across budget-specific policies, whereas Flextron obtains
multiple resource levels through one large-scale elastic post-training run.}
\label{tab:app_adaptation_cost}
\centering
\small
\setlength{\tabcolsep}{3.0pt}
\begin{tabular}{@{}l r r r@{}}
\toprule
Method & Shared stage & Per-budget policy & Total (1 / 3 budgets) \\
\midrule
CANest   & $20.48$M & $10.24$M & $30.72$M / $51.2$M \\
Flextron & $93.6$B & --      & $93.6$B / $93.6$B \\
\bottomrule
\end{tabular}
\vskip -0.08in
\end{table}

For one budget, CANest uses approximately $1/3047$ of Flextron's adaptation
data. Even when supporting three budgets, its total cost is approximately
$1/1828$ of Flextron's, remaining over three orders of magnitude smaller.

\paragraph{Accuracy comparison.}
Table~\ref{tab:app_flextron_accuracy} compares CANest with the published
static and dynamic Flextron results~\cite{flextron} on LLaMA-2
7B~\cite{llama2}. Because Flextron's $0.5\times$, $0.6\times$, and
$0.7\times$ tiers are indexed by remaining latency rather than parameter
ratio, we align them by their reported non-embedding active parameters out
of $6.5$B: $3.5$B ($53.8\%$), $4.0$B ($61.5\%$), and $4.2$B ($64.6\%$) for
Flextron Static, and $3.4$B ($52.3\%$), $3.9$B ($60.0\%$), and $4.1$B
($63.1\%$) for Flextron Dynamic. We evaluate on the five shared tasks---ARC-Easy~\cite{arc},
LAMBADA~\cite{lambada}, PIQA~\cite{piqa}, WinoGrande~\cite{winogrande}, and
HellaSwag~\cite{hellaswag}---and recompute an equally weighted average
(zero-shot for the first four tasks; 10-shot for HellaSwag). Flextron
Static applies one fixed subnetwork to all inputs, whereas Flextron Dynamic
selects input-dependent subnetworks; CANest pairs a budget-specific fixed
layer-wise attention schedule with token-wise FFN routing.

\paragraph{Results.}
Near $50\%$ active parameters, CANest ($50.4\%$) obtains a five-task average
of $58.93$, trailing Flextron Static ($66.38$ at $53.8\%$) and Dynamic
($66.80$ at $52.3\%$), with the largest gap on LAMBADA ($43.59$ vs.\
$62.90$). Flextron's $93.6$B-token elastic post-training adapts the
narrowest subnetworks more extensively than lightweight conversion from
dense weights.

At approximately $60\%$ active parameters, CANest achieves $68.19$,
exceeding Flextron Dynamic ($67.54$, $+0.65$) at the same reported
active-parameter ratio ($60.0\%$) and Flextron Static ($67.00$, $+1.19$)
despite using fewer active parameters ($60.0\%$ vs.\ $61.5\%$), while
matching or exceeding Flextron Dynamic on ARC-Easy, PIQA, WinoGrande, and
HellaSwag. Notably, CANest at $60.0\%$ active parameters also comes within
$0.39$ points of Flextron Dynamic's larger $0.7\times$ tier ($63.1\%$ active
parameters, $68.58$) and exceeds Flextron Static's $0.7\times$ tier
($64.6\%$, $67.00$). For reference at a higher budget, CANest at the $70\%$
budget reaches $71.63$ (using more active parameters than Flextron's
$0.7\times$ tiers at $63.1\%$--$64.6\%$ and therefore not directly
parameter-matched). Overall, Flextron retains an advantage at the narrowest
budget thanks to its $93.6$B-token training corpus, whereas at approximately
$60\%$ active parameters, CANest achieves competitive or better accuracy
with over three orders of magnitude fewer post-training token positions.

\onecolumn
\begin{table}[htb]
\caption{LLaMA-2 7B accuracy comparison with published Flextron
results~\cite{flextron}, aligned by actual non-embedding active parameters
(out of $6.5$B). Flextron's $0.5\times$, $0.6\times$, and $0.7\times$ tiers
denote remaining latency; the final column is the equally weighted average
of the five displayed tasks. Bold marks the best result within each
parameter-matched group; the final block is shown for reference because
CANest's $70\%$ budget uses more active parameters than Flextron's $0.7\times$
($63.1\%$--$64.6\%$) tiers.}
\label{tab:app_flextron_accuracy}
\centering
\small
\setlength{\tabcolsep}{3.4pt}
\begin{tabular}{@{}l r r r r r r r@{}}
\toprule
Method & Act.\ Params & ARC-E & LAMBADA & PIQA &
WinoGrande & HellaSwag & Average \\
\midrule
Flextron Static ($0.5\times$ lat.)  & 53.8\% (3.5B) & 65.90 & 61.70 & \textbf{74.80} & 61.90 & 67.60 & 66.38 \\
Flextron Dynamic ($0.5\times$ lat.) & 52.3\% (3.4B) & \textbf{66.50} & \textbf{62.90} & 74.10 &
\textbf{62.00} & \textbf{68.50} & \textbf{66.80} \\
CANest ($50\%$ budget)              & 50.4\%        & 58.38 & 43.59 & 72.74 & 57.70 & 62.25 & 58.93 \\
\midrule
Flextron Static ($0.6\times$ lat.)  & 61.5\% (4.0B) & 66.10 & \textbf{63.80} & 75.00 & 62.10 & 68.00 & 67.00 \\
Flextron Dynamic ($0.6\times$ lat.) & 60.0\% (3.9B) & 67.10 & \textbf{63.80} & 74.90 & 62.20 & 69.70 & 67.54 \\
\textbf{CANest ($60\%$ budget)}     & \textbf{60.0\%} & \textbf{71.09} & 59.46 & \textbf{76.55} &
\textbf{64.09} & \textbf{69.76} & \textbf{68.19} \\
\midrule
Flextron Static ($0.7\times$ lat.)  & 64.6\% (4.2B) & 65.80 & 64.20 & 75.60 & 62.30 & 67.10 & 67.00 \\
Flextron Dynamic ($0.7\times$ lat.) & 63.1\% (4.1B) & 68.60 & 65.10 & 76.10 & 63.70 & 69.40 & 68.58 \\
CANest ($70\%$ budget, ref.)        & $\sim 70\%$   & 71.84 & 67.48 & 77.26 & 68.35 & 73.21 & 71.63 \\
\bottomrule
\end{tabular}
\end{table}

\section{Complete Accuracy Results}
\label{app:full_main}

\paragraph{Evaluation protocol.}
We evaluate LLaMA-3~\cite{llama3}, LLaMA-2~\cite{llama2},
Qwen-2.5~\cite{qwen25}, and Qwen3~\cite{qwen3} on ARC-Easy and
ARC-Challenge~\cite{arc}, PIQA~\cite{piqa}, WinoGrande~\cite{winogrande},
and HellaSwag~\cite{hellaswag} using
LM-Evaluation-Harness~\cite{lmeval}. ARC-Easy, ARC-Challenge, PIQA, and
HellaSwag use acc-norm, while WinoGrande uses accuracy. Every average is
recomputed from the five displayed task metrics.

\paragraph{Baselines and result sources.}
Baselines include ShortGPT~\cite{shortgpt}, SliceGPT~\cite{slicegpt},
LLM Surgeon~\cite{llmsurgeon}, MoDeGPT~\cite{modegpt},
LLaMA-MoE~\cite{llamamoe}, CMoE~\cite{cmoe},
ToMoE~\cite{tomoe}, and DISP-LLM~\cite{displlm}. For a controlled
comparison, all CMoE and ToMoE rows across all four models are reproduced
from official code with default repository settings adapted to our
shared single-GPU RedPajama--Alpaca data and evaluation protocol. Because CMoE natively includes
low-rank recovery, we report the matched-parameter repaired model
(\emph{CMoE+LoRA}); for ToMoE, we report both the base $10\text{k}$-sequence
reproduction (\emph{ToMoE (Reproduced)}) and the matched-parameter low-rank
KL repaired variant (\emph{ToMoE+LoRA}). Active-parameter ratios for CANest,
CMoE+LoRA, ToMoE (Reproduced), and ToMoE+LoRA are measured averages over the
five tasks under hard selections; remaining pruning and MoE baselines follow
reported numbers in prior work~\cite{tomoe,displlm}.

\paragraph{Cross-protocol comparison with published ToMoE.}
For cross-protocol reference, Tables~\ref{tab:full_llama_results}
and~\ref{tab:full_qwen_results} also include published ToMoE scores
(\emph{ToMoE (Reported)}$^\dagger$), which train for $10{,}000$ iterations
at per-GPU batch size $1$ across $2$/$3$/$4$ A100 GPUs
($20\text{k}$/$30\text{k}$/$40\text{k}$ samples of up to $2{,}048$ tokens on
a $1{:}1{:}1$ WikiText/Alpaca/Code-Alpaca mixture) for LLaMA-2 7B /
LLaMA-3 8B / Qwen-2.5 14B~\cite{tomoe}. Across the five matched settings,
CANest outperforms \emph{ToMoE (Reported)} by $1.45$--$4.28$ points
($+2.70$/$+4.28$ on LLaMA-3 8B, $+3.56$/$+1.45$ on LLaMA-2 7B, and
$+1.65$ on Qwen-2.5 14B at the $50\%$ budget). Notably, on LLaMA-3 8B at both the $70\%$ and $60\%$ budgets, even
\emph{CANest w/o $\Delta W$}---keeping the original backbone weights
unmodified and training only the policy on $10\text{k}$ length-$1024$
sequences on a single GPU ($69.0\%$/$59.7\%$ active parameters)---reaches
$67.41\%$/$63.59\%$, surpassing \emph{ToMoE (Reproduced)}
($62.04\%$/$59.02\%$, $+5.37$/$+4.57$), \emph{ToMoE+LoRA}
($64.51\%$/$61.94\%$, $+2.90$/$+1.65$), and the 3-GPU
\emph{ToMoE (Reported)} baseline ($66.67\%$/$62.17\%$, $+0.74$/$+1.42$).

\paragraph{LLaMA-family and Qwen-family results.}
Table~\ref{tab:full_llama_results} reports the complete per-task results for
LLaMA-3 8B and LLaMA-2 7B, and Table~\ref{tab:full_qwen_results} reports
Qwen-2.5 14B and Qwen3-8B. CANest achieves the highest five-task average in
every matched active-parameter group across all four models, including
$+5.16$ points over ToMoE+LoRA on Qwen-2.5 14B at $50\%$ and
$+6.38$/$+4.29$/$+1.39$ points on Qwen3-8B ($70\%$/$60\%$/$50\%$,
$70.62\%$ vs.\ $64.24\%$, $66.67\%$ vs.\ $62.38\%$, and $61.82\%$ vs.\
$60.43\%$) while using fewer active parameters in every Qwen3-8B group.

\begin{table}[htb]
\caption{Complete five-task zero-shot accuracy on the LLaMA model family.
All CMoE+LoRA, ToMoE (Reproduced), and ToMoE+LoRA rows are reproduced from
official code under our shared single-GPU Red-Alpaca protocol.
$^\dagger$ToMoE (Reported) shows published cross-protocol reference scores
from~\citet{tomoe} ($10\text{k}$ iterations at batch size $1$/GPU across
$3$ A100 GPUs for LLaMA-3 8B and $2$ A100 GPUs for LLaMA-2 7B on
WikiText/Alpaca/Code-Alpaca); remaining baselines follow reported
scores~\cite{tomoe} (``FT'' denotes fine-tuning). Boldface and underlining
mark the best and second-best non-dense results within each group.}
\label{tab:full_llama_results}
\centering
\footnotesize
\setlength{\tabcolsep}{3.0pt}
\renewcommand{\arraystretch}{0.95}
\begin{tabular}{l c l r r r r r r}
\toprule
Model & Act.\ Params & Method & ARC-e & ARC-c & PIQA & WinoG. & HellaS. & Average \\
 & & & norm & norm & norm & acc & norm & \\
\midrule
LLaMA-3 8B & 100.0\% & Dense & 77.78 & 53.24 & 80.74 & 72.85 & 79.18 & 72.76 \\
\cmidrule{2-9}
 & 75.0\% & ShortGPT-Alpaca & 38.13 & \underline{31.40} & \underline{60.94} & 54.22 & 31.52 & 43.24 \\
 & 75.0\% & SliceGPT-Alpaca & \underline{44.44} & 29.27 & 57.56 & \underline{58.48} & \underline{41.08} & \underline{46.17} \\
 & 75.0\% & MoDeGPT-Alpaca & \textbf{67.05} & \textbf{41.13} & \textbf{75.52} & \textbf{69.61} & \textbf{66.49} & \textbf{63.96} \\
\cmidrule{2-9}
 & 74.8\% & CMoE+LoRA & 69.07 & 41.21 & 75.30 & 66.06 & 68.32 & 63.99 \\
 & 69.9\% & ToMoE (Reproduced) & 63.26 & 41.81 & 72.91 & 65.11 & 67.11 & 62.04 \\
 & 70.3\% & ToMoE+LoRA & 68.64 & 43.26 & 74.10 & \underline{68.27} & 68.26 & 64.51 \\
 & 70.0\% & ToMoE (Reported)$^\dagger$ & 71.55 & 44.71 & 76.28 & \textbf{68.98} & \underline{71.84} & 66.67 \\
 & 69.0\% & CANest w/o $\Delta W$ (Ours) & \underline{73.40} & \underline{45.48} & \underline{78.45} & 67.88 & 71.83 & \underline{67.41} \\
 & 68.3\% & \textbf{CANest (Ours)} & \textbf{77.44} & \textbf{49.74} & \textbf{79.27} & 68.19 & \textbf{72.23} & \textbf{69.37} \\
\cmidrule{2-9}
 & 64.7\% & CMoE+LoRA & 63.01 & 34.73 & 71.00 & 62.43 & 61.54 & 58.54 \\
 & 60.4\% & ToMoE (Reproduced) & 58.84 & 37.71 & 70.73 & 64.40 & 63.43 & 59.02 \\
 & 60.6\% & ToMoE+LoRA & 65.19 & 39.76 & 73.67 & 65.59 & 65.48 & 61.94 \\
 & 60.0\% & ToMoE (Reported)$^\dagger$ & 65.87 & \underline{41.64} & 73.61 & 63.30 & \underline{66.42} & 62.17 \\
 & 59.7\% & CANest w/o $\Delta W$ (Ours) & \underline{67.63} & 40.96 & \underline{76.12} & \textbf{67.09} & 66.16 & \underline{63.59} \\
 & 59.2\% & \textbf{CANest (Ours)} & \textbf{73.70} & \textbf{45.65} & \textbf{78.24} & \underline{66.14} & \textbf{68.53} & \textbf{66.45} \\
\cmidrule{2-9}
 & 54.6\% & CMoE+LoRA & 54.76 & 31.57 & 67.68 & 57.70 & 53.50 & 53.04 \\
 & 50.3\% & ToMoE (Reproduced) & 51.47 & 33.28 & 65.18 & \underline{61.72} & 57.29 & 53.79 \\
 & 50.7\% & ToMoE+LoRA & \underline{61.45} & \underline{36.77} & \underline{71.11} & \textbf{63.85} & \textbf{60.92} & \underline{58.82} \\
 & 49.7\% & \textbf{CANest (Ours)} & \textbf{66.20} & \textbf{38.48} & \textbf{75.57} & 61.48 & \underline{60.20} & \textbf{60.39} \\
\midrule
LLaMA-2 7B & 100.0\% & Dense & 74.58 & 46.25 & 79.11 & 69.06 & 75.99 & 69.00 \\
\cmidrule{2-9}
 & 60.0\% & ShortGPT & 41.16 & 29.94 & 60.12 & 60.46 & 43.67 & 47.07 \\
 & 60.0\% & SliceGPT & 36.49 & 24.57 & 54.90 & 53.43 & 34.80 & 40.84 \\
 & 60.0\% & LLM Surgeon & 52.31 & 30.29 & 69.26 & 54.38 & 48.04 & 50.86 \\
 & 60.0\% & MoDeGPT & 49.45 & 30.03 & 64.96 & 61.96 & 53.01 & 51.88 \\
 & 60.0\% & MoDeGPT-Alpaca & 59.76 & 34.73 & 70.35 & 64.40 & 58.63 & 57.57 \\
 & 62.4\% & CMoE+LoRA & 54.92 & 30.46 & 67.74 & 59.59 & 56.78 & 53.90 \\
 & 59.6\% & ToMoE (Reproduced) & 56.73 & 35.49 & 68.01 & 62.83 & 61.91 & 56.99 \\
 & 60.3\% & ToMoE+LoRA & 59.93 & 35.15 & 71.71 & \underline{64.80} & 63.68 & 59.06 \\
 & 60.0\% & ToMoE (Reported)$^\dagger$ & \underline{63.64} & \underline{38.74} & \underline{72.85} & 62.51 & \underline{65.84} & \underline{60.72} \\
 & 60.0\% & \textbf{CANest (Ours)} & \textbf{70.88} & \textbf{40.27} & \textbf{77.04} & \textbf{64.88} & \textbf{68.32} & \textbf{64.28} \\
\cmidrule{2-9}
 & 50.0\% & LLaMA-MoE E16A4 & 27.02 & 29.53 & 49.13 & 49.49 & 26.19 & 36.27 \\
 & 50.0\% & LLaMA-MoE E16A4 + FT & 35.52 & 26.88 & 49.13 & 55.71 & 34.07 & 40.26 \\
 & 50.0\% & LLaMA-MoE E8A2 & 25.76 & 27.22 & 50.92 & 47.51 & 26.02 & 35.49 \\
 & 50.0\% & LLaMA-MoE E8A2 + FT & 37.71 & 27.56 & 58.11 & 51.78 & 36.37 & 42.31 \\
 & 54.1\% & CMoE+LoRA & 46.04 & 27.73 & 64.04 & 55.41 & 46.93 & 48.03 \\
 & 50.1\% & ToMoE (Reproduced) & 51.89 & 30.80 & 67.03 & \underline{59.67} & 58.15 & 53.51 \\
 & 50.7\% & ToMoE+LoRA & \underline{57.66} & 32.34 & 70.18 & \textbf{61.80} & 59.70 & \underline{56.34} \\
 & 50.0\% & ToMoE (Reported)$^\dagger$ & 56.65 & \textbf{33.87} & \underline{71.00} & 58.56 & \underline{60.26} & 56.07 \\
 & 50.4\% & \textbf{CANest (Ours)} & \textbf{58.84} & \underline{33.28} & \textbf{73.50} & 59.59 & \textbf{62.40} & \textbf{57.52} \\
\bottomrule
\end{tabular}
\end{table}

\begin{table}[htb]
\caption{Complete five-task zero-shot accuracy on the Qwen model family.
All CMoE+LoRA, ToMoE (Reproduced), and ToMoE+LoRA rows are reproduced from
official code under our shared single-GPU Red-Alpaca protocol.
$^\dagger$ToMoE (Reported) shows published cross-protocol reference scores
from~\citet{tomoe} ($10\text{k}$ iterations at batch size $1$/GPU across
$4$ A100 GPUs on WikiText/Alpaca/Code-Alpaca); DISP-LLM follows its reported
scores~\cite{displlm}. Boldface and underlining mark the best and
second-best non-dense results within each group.}
\label{tab:full_qwen_results}
\centering
\small
\setlength{\tabcolsep}{2.5pt}
\begin{tabular}{l c l r r r r r r}
\toprule
Model & Act.\ Params & Method & ARC-e & ARC-c & PIQA & WinoG. & HellaS. & Average \\
 & & & norm & norm & norm & acc & norm & \\
\midrule
Qwen-2.5 14B & 100.0\% & Dense & 79.12 & 58.87 & 81.99 & 75.30 & 82.91 & 75.64 \\
\cmidrule{2-9}
 & 51.8\% & CMoE+LoRA & 53.79 & 32.08 & 65.78 & 58.09 & 53.86 & 52.72 \\
 & 50.0\% & DISP-LLM & 65.87 & 37.99 & 72.20 & \underline{58.51} & 60.63 & 59.04 \\
 & 50.2\% & ToMoE (Reproduced) & 54.84 & 33.45 & 67.41 & 58.41 & 55.88 & 54.00 \\
 & 50.4\% & ToMoE+LoRA & 61.99 & 36.09 & 71.55 & 58.41 & 60.79 & 57.77 \\
 & 50.0\% & ToMoE (Reported)$^\dagger$ & \underline{66.37} & \underline{39.16} & \underline{74.59} & \textbf{60.69} & \underline{65.57} & \underline{61.28} \\
 & 50.2\% & \textbf{CANest (Ours)} & \textbf{67.47} & \textbf{44.62} & \textbf{76.12} & 57.93 & \textbf{68.50} & \textbf{62.93} \\
\midrule
Qwen3-8B & 100.0\% & Dense & 80.68 & 56.83 & 77.75 & 67.80 & 74.96 & 71.60 \\
\cmidrule{2-9}
 & 70.7\% & CMoE+LoRA & 67.17 & 43.26 & 71.11 & 62.98 & 61.51 & 61.21 \\
 & 70.4\% & ToMoE (Reproduced) & 63.55 & 40.87 & 70.13 & 64.56 & 61.30 & 60.08 \\
 & 72.0\% & ToMoE+LoRA & \underline{70.54} & \underline{46.08} & \underline{73.29} & \underline{66.14} & \underline{65.14} & \underline{64.24} \\
 & 68.6\% & \textbf{CANest (Ours)} & \textbf{79.42} & \textbf{56.06} & \textbf{78.07} & \textbf{67.80} & \textbf{71.76} & \textbf{70.62} \\
\cmidrule{2-9}
 & 60.9\% & CMoE+LoRA & 61.87 & 37.12 & 66.65 & 58.72 & 53.83 & 55.64 \\
 & 59.8\% & ToMoE (Reproduced) & 60.86 & 40.53 & 68.82 & 61.09 & 58.80 & 58.02 \\
 & 61.2\% & ToMoE+LoRA & \underline{69.11} & \underline{43.69} & \underline{71.98} & \textbf{63.54} & \underline{63.57} & \underline{62.38} \\
 & 58.4\% & \textbf{CANest (Ours)} & \textbf{76.98} & \textbf{50.85} & \textbf{76.33} & \underline{62.43} & \textbf{66.75} & \textbf{66.67} \\
\cmidrule{2-9}
 & 51.1\% & CMoE+LoRA & 52.57 & 30.03 & 62.30 & 55.25 & 45.21 & 49.07 \\
 & 49.8\% & ToMoE (Reproduced) & 58.04 & 37.20 & 66.16 & \underline{60.38} & 55.19 & 55.39 \\
 & 50.5\% & ToMoE+LoRA & \underline{66.92} & \underline{40.87} & \underline{70.57} & \textbf{63.61} & \underline{60.18} & \underline{60.43} \\
 & 49.9\% & \textbf{CANest (Ours)} & \textbf{71.89} & \textbf{44.03} & \textbf{75.08} & 56.75 & \textbf{61.35} & \textbf{61.82} \\
\bottomrule
\end{tabular}
\end{table}

\end{document}